\documentclass{article}
\usepackage[T1]{fontenc}
\usepackage{microtype}
\usepackage{graphicx}
\usepackage{booktabs}
\usepackage{hyperref}
\usepackage{xurl}

\usepackage[preprint]{icml2027}
\hypersetup{pdfsubject={Preprint on reasoning benchmarks for language models}}

\usepackage{amsmath,amssymb,mathtools,amsthm}
\usepackage{tabularx,array,multirow}
\usepackage{enumitem}
\usepackage{colortbl}
\usepackage{placeins}
\usepackage{pgfplots}
\usetikzlibrary{positioning,arrows.meta}
\pgfplotsset{compat=1.18}
\definecolor{serA}{HTML}{165EA5}\definecolor{serB}{HTML}{BD4C13}\definecolor{serC}{HTML}{007963}
\setlist{nosep,topsep=3pt,leftmargin=*}
\newtheorem{proposition}{Proposition}


\newcommand{\CtlDiff}{$-$2.5}
\newcommand{\CtlHigh}{$+$0.2}
\newcommand{\CtlLow}{$-$5.4}
\newcommand{\CtlOthersWith}{62.1}
\newcommand{\CtlOthersWithout}{64.6}

\newcommand{\CtlTasksWith}{246}
\newcommand{\CtlTasksWithout}{244}
\newcommand{\FcAreaHigh}{0.89}
\newcommand{\FcAreaLow}{0.63}
\newcommand{\FcAreaRho}{0.59}
\newcommand{\FcAreaRhoHigh}{0.74}
\newcommand{\FcAreaRhoLow}{0.31}

\newcommand{\FcEntries}{15}
\newcommand{\FcForecasts}{5{,}268}
\newcommand{\FcHighBinSolved}{97}

\newcommand{\FcLowBinSolved}{48}

\newcommand{\FcMean}{0.53}
\newcommand{\FcReplies}{5{,}714}
\newcommand{\FcSkillAbove}{2}

\newcommand{\FcSolved}{0.79}

\newcommand{\FlagEarlier}{158 to 29}
\newcommand{\FlagLater}{135 to 53}

\newcommand{\GenAlikeAuth}{0.29}

\newcommand{\GenAlikeOwn}{0.36}
\newcommand{\GenAlikeShip}{0.38}
\newcommand{\GenAlikeTier}{0.42}
\newcommand{\GenAlikeTune}{0.30}

\newcommand{\GenAuthCost}{5{,}016}

\newcommand{\GenAuthLeaders}{1.26}

\newcommand{\GenAuthPatterns}{58}
\newcommand{\GenAuthPerHundred}{46}
\newcommand{\GenAuthSpread}{0.19}
\newcommand{\GenAuthTasks}{1{,}824}
\newcommand{\GenAuthTokens}{10{,}100}

\newcommand{\GenByLeaders}{1.92}
\newcommand{\GenByLeadersTasks}{459}
\newcommand{\GenByOthers}{1.04}
\newcommand{\GenByOthersTasks}{1{,}365}

\newcommand{\GenShipDiff}{$+$0.37}
\newcommand{\GenShipDiffHigh}{$+$0.86}
\newcommand{\GenShipDiffLow}{$-$0.08}
\newcommand{\GenShipLeaders}{1.63}

\newcommand{\GenShipPatterns}{56}
\newcommand{\GenShipPerHundred}{46}

\newcommand{\GenShipSpread}{0.13}
\newcommand{\GenShipTasks}{200}
\newcommand{\GenShipTokens}{19{,}500}

\newcommand{\GenStyleChance}{4}

\newcommand{\GenStyleSame}{22}

\newcommand{\GenTuneCost}{1{,}687}

\newcommand{\GenTuneLeaders}{3.07}

\newcommand{\GenTunePatterns}{60}
\newcommand{\GenTunePerHundred}{36}

\newcommand{\GenTuneTasks}{200}
\newcommand{\GenTuneTokens}{33{,}900}

\newcommand{\GenTuningBeyond}{19}
\newcommand{\GenTuningCost}{521}
\newcommand{\GenTuningHardest}{13}
\newcommand{\GenTuningSolves}{1{,}752}
\newcommand{\GenTuningTasks}{584}
\newcommand{\OddsBeyond}{3}

\newcommand{\OddsPairs}{87}

\newcommand{\OpsAbduction}{4}
\newcommand{\OpsConstruction}{7}
\newcommand{\OpsDeduction}{5}
\newcommand{\OpsFamilies}{25}
\newcommand{\OpsInduction}{4}
\newcommand{\OpsPlanning}{5}

\newcommand{\OutArena}{0.69}

\newcommand{\OutBroadUpper}{0.90}

\newcommand{\OutEpoch}{0.95}

\newcommand{\OutEpochUpper}{0.86}

\newcommand{\OutMath}{0.91}

\newcommand{\PairsConfirmed}{24}
\newcommand{\PairsDistinct}{23}
\newcommand{\PairsEffort}{10}

\newcommand{\PairsExpected}{27}
\newcommand{\PairsRelease}{8}
\newcommand{\PairsReleaseConfirmed}{3}

\newcommand{\PairsTier}{10}

\newcommand{\PairsTotal}{29}
\newcommand{\PlaceAbsGap}{32}
\newcommand{\PlaceInside}{5}

\newcommand{\PlaceTotal}{8}

\newcommand{\PredThreeCloseGames}{3{,}723}

\newcommand{\PredThreeCloseWon}{66}

\newcommand{\PredThreeGames}{22{,}281}

\newcommand{\PredThreeWon}{88}

\newcommand{\PredTwoCloseGames}{3{,}028}

\newcommand{\PredTwoCloseWon}{68}

\newcommand{\PredTwoGames}{24{,}083}

\newcommand{\PredTwoWon}{92}

\newcommand{\RelDeveloperZ}{-0.2}

\newcommand{\RelModelZ}{+0.5}

\newcommand{\RetestChange}{$-$0.64}
\newcommand{\RetestCopies}{41 to 11}
\newcommand{\RetestHigh}{$+$0.42}
\newcommand{\RetestHighSame}{96.0}
\newcommand{\RetestLow}{$-$1.69}
\newcommand{\RetestMediumSame}{88.5}
\newcommand{\RetestOriginals}{37 to 5}
\newcommand{\RetestSeriesChange}{$-$0.75}
\newcommand{\RetestTasks}{400}

\newcommand{\RetroTwoAbsGap}{31}
\newcommand{\RetroTwoInside}{9}
\newcommand{\RetroTwoTotal}{10}

\newcommand{\ScorePairsAll}{661}
\newcommand{\ScorePairsDifferent}{6}

\newcommand{\SecondMidSame}{80}

\newcommand{\SecondTopSame}{98}

\newcommand{\SerAllMean}{1633}
\newcommand{\SerAnchorEntries}{25}
\newcommand{\SerAnchorMove}{22}

\newcommand{\SerAstraNew}{2318}

\newcommand{\SerAstraOld}{2300}

\newcommand{\SerDevelopers}{16}
\newcommand{\SerDraws}{10{,}000}
\newcommand{\SerDrawsUnits}{10{,}000}
\newcommand{\SerEntrants}{44}

\newcommand{\SerGames}{374{,}012}
\newcommand{\SerNeon}{2317}
\newcommand{\SerNeonBound}{2238}

\newcommand{\SerOpenWeights}{20}

\newcommand{\SerOrderedFamilies}{851}
\newcommand{\SerOrderedTasks}{893}
\newcommand{\SerPairsAll}{946}

\newcommand{\SerSolves}{111{,}126}
\newcommand{\SerTasks}{5{,}235}

\newcommand{\SerUnitsRedrawn}{1}
\newcommand{\SerViewShift}{8}
\newcommand{\SerWidthAuthors}{35}
\newcommand{\SerWidthDevelopers}{47}

\newcommand{\SerWidthFamilyMedian}{57}
\newcommand{\SerWidthMedian}{25}

\newcommand{\TOneCancelRho}{0.95}

\newcommand{\TOneCancelRhoLow}{0.98}
\newcommand{\TOneCancelSlope}{1.00}
\newcommand{\TOneCapShare}{15}

\newcommand{\TOneEntrants}{25}

\newcommand{\TOneForecastBias}{37}

\newcommand{\TOneForecastRho}{0.27}
\newcommand{\TOneHalvesFamily}{0.97}

\newcommand{\TOneHalvesTask}{0.99}
\newcommand{\TOneHalvesTopSix}{0.94}

\newcommand{\TOneHeadToHead}{1.26}
\newcommand{\TOneHeldOut}{89}

\newcommand{\TOneHomeOnTarget}{4}

\newcommand{\TOneLeaderSolved}{98}

\newcommand{\TOneLevelLow}{78}
\newcommand{\TOneLevelMid}{69}
\newcommand{\TOneLevelRho}{0.92}
\newcommand{\TOneLevelRhoHigh}{0.97}
\newcommand{\TOneLevelRhoLow}{0.79}
\newcommand{\TOneLevelTop}{51}

\newcommand{\TOneOffset}{0.04}
\newcommand{\TOneOpening}{897}
\newcommand{\TOneOpsAgreement}{0.95}
\newcommand{\TOneOwnExpected}{11{,}108}
\newcommand{\TOneOwnWon}{11{,}145}
\newcommand{\TOneOwnZ}{0.3}
\newcommand{\TOnePairMisfit}{21}

\newcommand{\TOnePairs}{11}

\newcommand{\TOnePairsExpected}{10}

\newcommand{\TOneSequences}{619}

\newcommand{\TOneSlope}{0.99}
\newcommand{\TOneSlots}{2{,}476}
\newcommand{\TOneSolves}{45{,}009}
\newcommand{\TOneTasks}{1{,}824}

\newcommand{\TOneTopSolved}{98}
\newcommand{\TOneTwoDevShare}{54}

\newcommand{\TThreeCancelRho}{0.95}

\newcommand{\TThreeCancelRhoLow}{0.96}
\newcommand{\TThreeCancelSlope}{0.77}
\newcommand{\TThreeCapShare}{31}

\newcommand{\TThreeEntrants}{19}

\newcommand{\TThreeForecastBias}{50}

\newcommand{\TThreeForecastRho}{0.08}
\newcommand{\TThreeHalvesFamily}{0.97}

\newcommand{\TThreeHalvesTask}{0.98}
\newcommand{\TThreeHalvesTopSix}{0.77}

\newcommand{\TThreeHeadToHead}{0.53}
\newcommand{\TThreeHeldOut}{89}

\newcommand{\TThreeHomeOnTarget}{0}

\newcommand{\TThreeLeaderSolved}{97}

\newcommand{\TThreeLevelLow}{88}
\newcommand{\TThreeLevelMid}{77}
\newcommand{\TThreeLevelRho}{0.89}
\newcommand{\TThreeLevelRhoHigh}{0.93}
\newcommand{\TThreeLevelRhoLow}{0.72}
\newcommand{\TThreeLevelTop}{67}

\newcommand{\TThreeNeonMissing}{18}
\newcommand{\TThreeOffset}{0.07}
\newcommand{\TThreeOpening}{851}
\newcommand{\TThreeOpsAgreement}{0.99}
\newcommand{\TThreeOwnExpected}{5{,}716}
\newcommand{\TThreeOwnWon}{5{,}790}
\newcommand{\TThreeOwnZ}{0.9}
\newcommand{\TThreePairMisfit}{9}

\newcommand{\TThreePairs}{8}

\newcommand{\TThreePairsExpected}{7}

\newcommand{\TThreeSequences}{473}

\newcommand{\TThreeSlope}{1.00}
\newcommand{\TThreeSlots}{1{,}892}
\newcommand{\TThreeSolves}{32{,}382}
\newcommand{\TThreeTasks}{1{,}714}

\newcommand{\TThreeTopSixFamiliesShare}{53}

\newcommand{\TThreeTwoDevShare}{62}

\newcommand{\TTwoCancelHigh}{1.07}

\newcommand{\TTwoCancelLow}{0.65}
\newcommand{\TTwoCancelRho}{0.92}

\newcommand{\TTwoCancelRhoLow}{0.96}
\newcommand{\TTwoCancelSlope}{1.23}
\newcommand{\TTwoCapShare}{17}

\newcommand{\TTwoEntrants}{20}

\newcommand{\TTwoForecastBias}{50}

\newcommand{\TTwoForecastRho}{0.21}
\newcommand{\TTwoHalvesFamily}{0.97}

\newcommand{\TTwoHalvesTask}{0.98}
\newcommand{\TTwoHalvesTopSix}{0.94}

\newcommand{\TTwoHeadToHead}{0.74}
\newcommand{\TTwoHeldOut}{88}

\newcommand{\TTwoHomeOnTarget}{1}

\newcommand{\TTwoLeaderSolved}{97}

\newcommand{\TTwoLevelRho}{0.92}
\newcommand{\TTwoLevelRhoHigh}{0.97}
\newcommand{\TTwoLevelRhoLow}{0.74}

\newcommand{\TTwoOffset}{0.20}
\newcommand{\TTwoOpening}{834}
\newcommand{\TTwoOpsAgreement}{0.99}
\newcommand{\TTwoOwnExpected}{6{,}061}
\newcommand{\TTwoOwnWon}{6{,}103}
\newcommand{\TTwoOwnZ}{0.5}
\newcommand{\TTwoPairMisfit}{12}

\newcommand{\TTwoPairs}{10}

\newcommand{\TTwoPairsExpected}{10}

\newcommand{\TTwoSequences}{498}

\newcommand{\TTwoSlope}{1.01}
\newcommand{\TTwoSlots}{1{,}992}
\newcommand{\TTwoSolves}{33{,}735}
\newcommand{\TTwoTasks}{1{,}697}

\newcommand{\TTwoTopSolved}{97}
\newcommand{\TTwoTwoDevShare}{58}

\icmltitlerunning{The Turandot Protocol for Self-Renewing Reasoning Benchmarks}

\begin{document}

\twocolumn[
  \icmltitle{The Turandot Protocol for Self-Renewing Reasoning Benchmarks}
  \begin{icmlauthorlist}
    \icmlauthor{Jens Lehmann}{tud,amz}\qquad
    \icmlauthor{Sahar Vahdati}{tud,tib,luh}
  \end{icmlauthorlist}
  \icmlaffiliation{tud}{TUD Dresden University of Technology, Germany}
  \icmlaffiliation{amz}{Amazon}
  \icmlaffiliation{tib}{TIB -- Leibniz Information Centre for Science and Technology, Hannover, Germany}
  \icmlaffiliation{luh}{Leibniz University Hannover, Germany}
  \icmlcorrespondingauthor{Jens Lehmann}{jens.lehmann@tu-dresden.de}
  {\centering\small\url{https://frontierladder.ai}\par}

  \icmlkeywords{evaluation, benchmarks, reasoning, language models, rating}
  \vskip 0.3in
]
\printAffiliationsAndNotice{Jens Lehmann conducted this work outside of Amazon.\par}

\begin{abstract}
Fixed reasoning benchmarks can quickly saturate as language models improve, and published problems may enter the pretraining data of later models. We investigate whether increasingly capable models can generate progressively more challenging reasoning problems for their peers. In Turandot, our self-renewing protocol for evaluating reasoning in language models, participants both write and solve problems, and returning models link scores across tournaments. We designed \OpsFamilies{} reasoning task families covering construction, planning, deduction, induction and abduction, with programs that screen proposed problems and grade solutions. Across three tournaments, we graded \SerSolves{} attempts by \SerEntrants{} model configurations on \SerTasks{} scored tasks. Across all three tournaments, solver ability correlated strongly with the difficulty of authored tasks (Spearman's $\rho = \TThreeLevelRho$--$\TOneLevelRho$).
\end{abstract}

\begin{figure*}[t]
\centering
\input{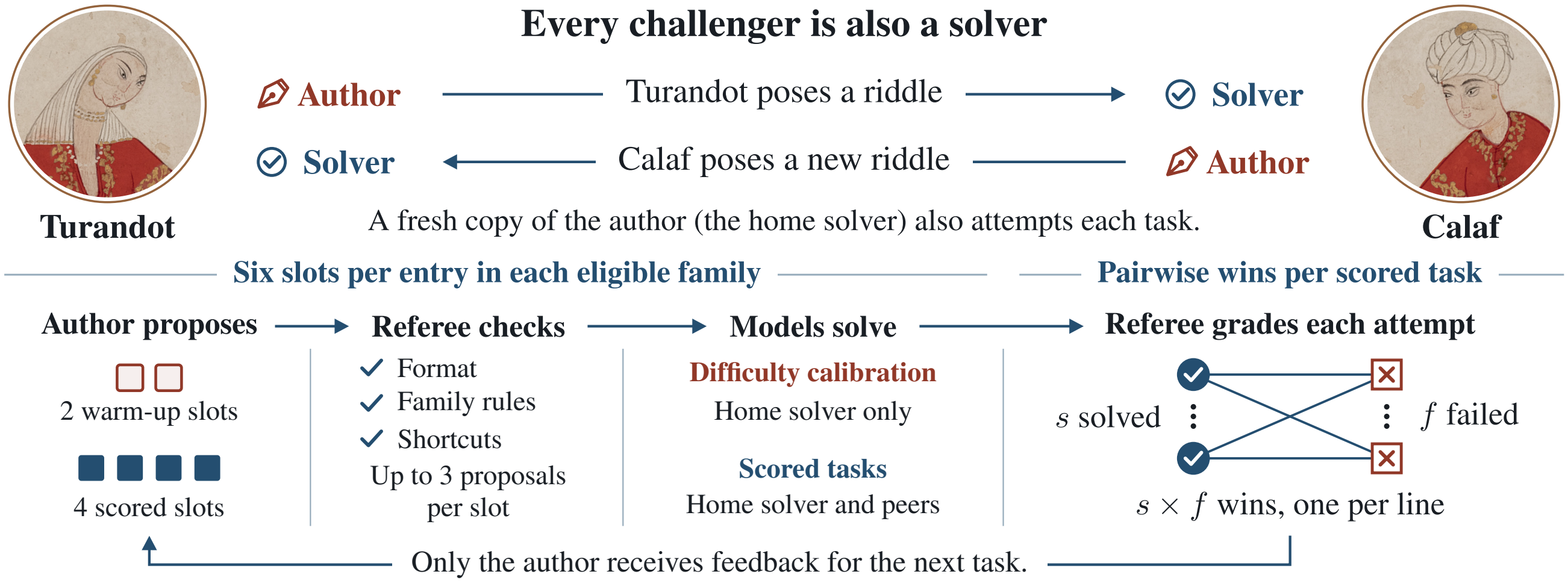}\par
\caption{\textbf{Reversal of roles in Turandot.} The author uses warm-up feedback to adjust difficulty. On a scored task, each of the $s$ successful solvers beats all $f$ unsuccessful solvers. The portraits are details of \emph{Bahram Gur in the Red Pavilion} from Nezami's \emph{Haft Paykar} (\href{https://www.metmuseum.org/art/collection/search/924978}{The Met, 2025.290, ca.~1520, CC0}).}
\label{fig:slot}
\end{figure*}

\section{Introduction}
\label{sec:intro}
Reasoning problems that challenge one generation of language models may become routine for subsequent generations. Reusing problems helps track progress in theorem proving \citep{sutcliffe1998tptp} and planning \citep{mcdermott2000planning}, but fixed tests can quickly saturate. On ARC-AGI-3, the best agent score rose from below 1\% to 100\% in under nine months \citep{arc3launch,arc2026results}. Saturation can occur well below 100\%. \citet{akhtar2026plateau} found high or very high saturation on 29 of 60 benchmarks, including LiveBench, where top scores clustered near~79\%.

Published problems can also enter the pretraining data of later language models \citep{oren,livebench}. To refresh a benchmark, researchers recruit human authors \citep{dynabench}, collect new questions \citep{livebench} or build generators \citep{dyval,reasoninggym}. Designing new benchmarks requires anticipating the capabilities of future models. In programming and mathematics, models already write problems for one another \citep{skate,ttg,mathduels}. \emph{Can stronger solvers write harder problems across a broader range of reasoning tasks?}

In \emph{Turandot}, we distinguish five operations by what a solver must produce (Table~\ref{tab:operations}). Following LogiGLUE \citep{luo2023logiglue}, we ask models to derive consequences from rules (\emph{deduction}), infer rules from examples (\emph{induction}) and explain observations (\emph{abduction}). Drawing on the distinction between design and planning \citep{breuker1994}, we also ask them to build objects that meet a specification (\emph{construction}) and choose actions to reach a goal (\emph{planning}).

We designed and audited \OpsFamilies{} task families against ten criteria with assistance from language models. The rules stay fixed as models write new problems for each tournament. Each model attempts every eligible problem, including its own, in a fresh context without tools. Authors earn credit only for problems they solve and others miss. Returning models let us compare scores across different sets of problems, much as common test takers link examinations \citep{rasch,choppin}. We make three contributions.

\begin{itemize}
\item \textbf{A self-renewing reasoning benchmark.}
Programs screen proposals for validity and known shortcuts, then grade solutions. We release executable graders for five demonstration families (Sections~\ref{sec:protocol}--\ref{sec:families} and Appendix~\ref{app:demo}).

\item \textbf{Task difficulty and author ability.}
We evaluated \SerEntrants{} configurations from \SerDevelopers{} developers on \SerTasks{} scored tasks. In all three tournaments, stronger solvers wrote harder problems even when we measured strength only on tasks written by others (Sections~\ref{sec:series}--\ref{sec:level}).

\item \textbf{Scoring within and across tournaments.}
Author rewards are separate from solver scores. We show that on a complete common schedule the scores rank entries by the number solved. In an exploratory test of 190 pairs across tournaments, Bradley--Terry ratings and adjusted accuracy each recovered eight more head-to-head winners than raw accuracy (Sections~\ref{sec:protocol}, \ref{sec:ladder} and~\ref{sec:placement}).
\end{itemize}

\section{The Turandot Protocol}
\label{sec:protocol}
An \emph{entry} is a model with fixed inference settings, including reasoning effort. A \emph{family} defines the rules, answer format and a program (the \emph{referee}) that checks tasks and answers. We fix the entries, families, number of proposal slots (Section~\ref{sec:slot}) and resource limits (Section~\ref{sec:resources}) before each tournament. Authors and solvers cannot call APIs, run code, search externally or retrieve documents.

\subsection{From Warm-Up to Scored Tasks}
\label{sec:slot}
In each eligible family, an entry has six \emph{slots}, each for one task (Figure~\ref{fig:slot}). The first two form an unscored \emph{warm-up}. Only a fresh copy of the author (the \emph{home solver}) attempts these tasks. The author sees the outcomes and can adjust difficulty for the four scored slots. A pilot informed the choice of two warm-up slots (Appendix~\ref{app:control}).

\textbf{Author.} We ask for the hardest tasks the home solver can solve about half the time. The author predicts what fraction of the other eligible entries (its \emph{peers}) will succeed.

\textbf{Referee (admission).} The referee checks the format and applies the family's tests (\emph{gates}, Section~\ref{sec:families}). It can reject a duplicate or a task solved by a known shortcut. It explains rejections and computes a reference answer when possible. Authors get up to three tries per slot. Unfilled slots are void.

\textbf{Solver.} On a scored task, the home solver and each peer get one attempt. They cannot see the author's transcript, predictions or reference answer.

\textbf{Referee (grading).} Any valid solution at least as good as the reference passes. Two solvers can earn full credit with different answers. Malformed answers fail.

\textbf{Feedback to the author.} Only the author sees prior outcomes, including the home solver's success rate. We ask it to make each new task different in kind and to adjust difficulty towards the target.

\subsection{The Tournament Score}
Let $K$ entries have $N$ scored slots in total. For a graded attempt, $Y_{it}$ is one if entry $i$ solves task $t$ and zero otherwise. Set $D_{ijt}=Y_{it}-Y_{jt}$ when both grades exist and $D_{ijt}=0$ otherwise, including void slots. Define
\begin{equation}
  S_i=\frac12+\frac{1}{2N(K-1)}\sum_{t=1}^{N}\sum_{j\ne i}D_{ijt}.
  \label{eq:score}
\end{equation}
A win earns one point, a loss zero and a tie half. If either grade is missing, we split the point so neither entry gains on the other. The fixed denominator preserves the weight of each observed comparison. Void slots shrink all margins equally. Missing grades can pull some scores towards $1/2$ more than others (Appendix~\ref{app:proofs}).

Suppose only $A$ and $C$ solve $A$'s task in a field of four. Each beats two opponents and ties one, scoring $(2+\tfrac12)/3=5/6$. The others each score $1/6$. Switching authorship to $B$ changes only the author reward.

With complete grading, $\sum_{j\ne i}D_{ijt}=K Y_{it}-\sum_jY_{jt}$ on each admitted task, so
\begin{equation}
  S_i-S_j=\frac{K}{2(K-1)}\cdot\frac1N\sum_{t}D_{ijt}.
  \label{eq:margin}
\end{equation}
Thus scores rank entries by the number solved and pairwise majorities cannot cycle (Appendix~\ref{app:proofs}). With incomplete grading, Eq.~\eqref{eq:margin} need not hold. Each graded pair still counts even if a third grade is missing. The Bradley--Terry rating pools decisive comparisons across tournaments and adjusts for opponent strength (Section~\ref{sec:ladder}). Fitted separately within each tournament, it disagrees with the score on \ScorePairsDifferent{} of \ScorePairsAll{} pair orderings (Appendix~\ref{app:policy}).

\subsection{Author Incentives and Task Difficulty}
When the home solver succeeds, the author earns one point per peer that fails. This reward never enters the ranking. Suppose a solver of strength $\beta$ succeeds on a task of difficulty $\theta$ with probability $\sigma(\beta-\theta)$, where $\sigma(x)=1/(1+e^{-x})$. Assume independent outcomes conditional on the task.

\begin{proposition}
\label{prop:midpoint}
The expected reward of author $a$ against peer $b$, $\sigma(\beta_a-\theta)\bigl(1-\sigma(\beta_b-\theta)\bigr)$, peaks at $m_b=(\beta_a+\beta_b)/2$. For any nonempty field of peers, the total expected reward has a unique maximum at a difficulty in $[\min_b m_b,\max_b m_b]$.
\end{proposition}

Against a stronger peer, maximising the difference in solve rates would favour trivial or impossible tasks. Home wins favour intermediate difficulty. The optimal home success rate is 50\% if all peers match the author, above 50\% if all are weaker and below 50\% if all are stronger. For heterogeneous participants, the optimum depends on the distribution of ability differences (Appendix~\ref{app:proofs}).

\subsection{Resource Policy and Missing Grades}
\label{sec:resources}
Both roles use the registered effort and allow 128,000 output tokens per reply, including reasoning. Exhausting this allowance without a valid answer counts as failure. We allow time for a full reply and retry up to twice if none arrives.
By default, provider filter stops and absent replies leave grades missing. Either omission may be systematic. In separate analyses we count one as a failure and omit the other. We added the test for absent replies after an interim look at tournament three (Section~\ref{sec:views}).
We store the requests and replies and replay admission and grading offline (Appendix~\ref{app:protocol}).

\section{Task Families}
\label{sec:families}
Before the first tournament, we worked with language models to design and audit every ranked family. We inspected each family ourselves in a viewer over several rounds: we read the author and solver requests, attempted tasks, checked the criteria a person can judge, and submitted answers to test the grader. Ten questions guided our code checks and trials with authors and solvers. We then fixed each family's rules, instructions, admission tests and grader.

\begin{enumerate}[itemsep=2.5pt]
\item \emph{Headroom.} Can tasks grow harder within the referee's computational limits?
\item \emph{Diversity.} Do authors vary the structure of tasks?
\item \emph{Equal credit.} Do all equally good solutions pass?
\item \emph{Sufficiency.} Is every enforced constraint explicit?
\item \emph{Exact grading.} Can the referee certify solvability and grade every admitted task within its budget?
\item \emph{Invariance.} Does relabelling preserve correctness?
\item \emph{Shortcuts.} Do tasks resist simple baselines?
\item \emph{Authorship.} Can models write valid, challenging tasks without tools?
\item \emph{Reasoning.} Does success depend more on choosing a strategy than on repeating routine calculations?
\item \emph{Separation.} Do tasks distinguish solvers across the field, including the strongest?
\end{enumerate}

\textbf{Admitting a task.}
The author objective alone cannot exclude tasks that admit unintended solution strategies. In the parcels demonstration family, the author divides a grid into connected regions of equal size. The referee checks the partition, places each letter once per region and hides the boundaries (Figure~\ref{fig:parcels}). It rejects a grid if dividing it into identical rectangular blocks gives a valid solution.

\textbf{Grading an answer.}
The author's partition establishes solvability. Requiring solvers to reproduce it would reject about nine in ten correct answers in the demonstration run. The grader accepts any partition that covers the grid with connected regions, each containing every letter once.

\textbf{What the ranking covers.}
We group the \OpsFamilies{} ranked families by their main reasoning operation. \OpsConstruction{} concern construction, \OpsPlanning{} planning, \OpsDeduction{} deduction, \OpsInduction{} induction and \OpsAbduction{} abduction (Appendix~\ref{app:operations}). Two present images. Text-only entries write and solve tasks in the other 23.

\textbf{Why keep family rules private?}
ARC-AGI-2, FrontierMath and Humanity's Last Exam withhold test problems \citep{arc2,frontiermath,hle}. We keep both the ranked tasks and their family rules private. Because the rules recur, developers could use them to generate training examples or select models on replicas of future tests. API providers see the requests they serve. \href{https://developers.openai.com/api/docs/guides/your-data}{OpenAI} and \href{https://privacy.claude.com/en/articles/7996868-is-my-data-used-for-model-training}{Anthropic}, for example, exclude API data from training by default.

\textbf{How we checked the ranked grades.}
Claude Fable 5.2 reproduced all 528 grades in a sample enriched for difficult tasks, with access to reference answers. Without references, GPT-6.2 Astra reproduced all 528 grades in a fresh random sample. Both models competed in Turandot. Excluding entrants from the audits would rule out many of the strongest available solvers (Appendix~\ref{app:protocol}).

\textbf{Materials for verification.}
The ancillary files let readers refit rankings from outcome tables and rerun admission and grading for all five demonstration families (Appendix~\ref{app:demo}).

\section{The Ladder}
\label{sec:ladder}
Evaluating a new model does not require direct comparisons with every previously evaluated model. We can compare two entries that never meet if they share opponents across tournaments. Returning entries provide these links, and earlier results still count when a model is no longer available.

\textbf{Count decisive comparisons.}
A \emph{decisive comparison}, or \emph{game}, occurs when two entries receive grades on a task and exactly one solves it. That entry wins. With $s$ successes and $f$ failures, a task produces $sf$ games (Figure~\ref{fig:slot}). In the example in Section~\ref{sec:protocol}, $A$ and $C$ each beat $B$ and $D$. Changing $A$'s success to a failure removes two wins and gives $C$ another win. We keep all games on a task together when estimating uncertainty. Unanimous successes and unanimous failures both contribute zero games. For that reason we report accuracy alongside ratings.

\textbf{Pool games across tournaments.}
We fit a Bradley--Terry rating \citep{bt} to all games to date. Under the independent logistic model of Proposition~\ref{prop:midpoint}, the common difficulty $\theta_t$ cancels once we condition on a decisive outcome. We obtain
\begin{equation}
  \Pr\bigl(i\text{ solved}\mid\text{exactly one of }i,j\text{ did}\bigr)=\frac{e^{\beta_i}}{e^{\beta_i}+e^{\beta_j}}\,.
  \label{eq:cancel}
\end{equation}
This is the pairwise Rasch argument \citep{rasch,choppin,zwinderman}. It motivates pooling if each entry's strength is stable across tasks and tournaments. Interactions between entries and task types can violate that assumption. We test it in Sections~\ref{sec:stable} and~\ref{sec:placement}.

We refer to the resulting cumulative ranking as the \emph{ladder}. At each update we shift the ratings so the \SerAnchorEntries{} original entries average 1500. This lets the overall mean rise as stronger models enter. Even an absent entry's rating can change when we refit its opponents. For a gap of 400 Elo points, the model gives the higher-rated entry ten-to-one odds of winning a decisive comparison. The observed win rate for the same gap can vary with the task mix (Section~\ref{sec:stable}).

\textbf{Select returning entries.}
Each later tournament pairs newcomers with ten returning entries. We sample across the ladder and give higher-ranked entries a greater chance of returning. An eligible entry at rank $p$ returns with probability $\min(1,c/p)$, with $c$ set so the probabilities sum to ten. A seeded draw selects exactly ten (Appendix~\ref{app:protocol}). The cost of the new tournament then depends on the number of newcomers rather than the length of the historical list.

\textbf{New entries.}
Anyone can nominate a released model by sending its release link and reasoning setting to the \href{https://frontierladder.ai/evaluations.html\#public}{benchmark maintainers}{} (Appendix~\ref{app:protocol}). For a provisional rating, a newcomer attempts a sample of earlier tasks and writes none. We compare its grades with those of the original solvers (Section~\ref{sec:placement}).

\section{A Series of Three Tournaments}
\label{sec:series}
\textbf{Design.}
We ran three successive tournaments with 38 model releases from \SerDevelopers{} developers. We grouped releases into three cohorts by date, through 30 September, from 1 October through 16 November and from 17 November onwards (Appendix~\ref{app:entries}). Counting reasoning settings separately gives \SerEntrants{} entries, including \SerOpenWeights{} open-weight configurations. The tournaments had \TOneEntrants{}, \TTwoEntrants{} and \TThreeEntrants{} entries and yielded \TOneTasks{}, \TTwoTasks{} and \TThreeTasks{} scored tasks, respectively (Table~\ref{tab:series}). The families, scoring rules and token allowance stayed fixed. In tournament three we replaced the image qualification test with a declaration of image support. A model can accept images even if it fails our test (Appendix~\ref{app:protocol}).

\textbf{Analysis plan.}
We wrote the first plan during the tournament before inspecting results, and the next two before those tournaments began. Appendix~\ref{app:marks} reports the targets and outcomes. The supplement explains how we recorded amendments. We use $^\dagger$ for exploratory analyses motivated by the results and distinguish follow-up experiments planned before their own runs.
On \SerTasks{} scored tasks, \SerSolves{} graded attempts yielded \SerGames{} decisive comparisons. We report Spearman rank correlations and 95\% percentile intervals unless stated otherwise.

\textbf{Interpreting the intervals.}
\emph{Task-based bootstrap intervals} quantify sensitivity to the sampled tasks. We draw \SerTasks{} tasks with replacement and refit the ladder, keeping all comparisons on each task together. \emph{Family-based intervals} quantify sensitivity to the composition of task families. We draw \OpsFamilies{} whole families with replacement. If a family is drawn twice, all its tasks across all three tournaments count twice. This keeps sequences that share feedback together.

For each scheme we refit the ladder on \SerDraws{} draws and report the middle 95\% of the resulting ratings. For a pair of entries we take the difference within each draw. We chose the families deliberately, so the family interval measures sensitivity to their relative weight. These intervals do not estimate performance on unseen task families.

\begin{table*}[t]
\caption{All \SerEntrants{} entries from 38 releases. Ticks show pooled ratings and bars show 95\% intervals from resampling families. Cost is the estimated mean in US cents per solver attempt. Shading and bold costs mark the ten entries on the Pareto frontier.$^\dagger$}
\label{tab:cost-ladder}
\centering
\begingroup
\definecolor{clBlue}{HTML}{115994}
\definecolor{clInk}{HTML}{162F45}
\definecolor{clCloud}{HTML}{50677A}
\definecolor{clPale}{HTML}{D9E2E9}
\definecolor{clLt}{HTML}{EBF4FB}
\begin{tikzpicture}[x=1pt,y=-1pt,inner sep=0pt,font=\footnotesize,text=clInk]
\path[use as bounding box] (0,0) rectangle (487,231);
\newcommand{\ladderrow}[7]{%
  \pgfmathsetmacro{\rowpos}{24.7+9.5*mod(#1-1,22)}
  \ifnum#1>22 \def\rowshift{249pt}\else\def\rowshift{0pt}\fi
  \begin{scope}[xshift=\rowshift]
    \ifnum#7=1
      \fill[clLt] (0,{\rowpos-4.5}) rectangle (238,{\rowpos+4.8});
    \fi
    \node[anchor=east,text=clCloud] at (10,\rowpos) {#1};
    \node[anchor=west] at (13.5,\rowpos) {#2};
    \node[anchor=east] at (152.3,\rowpos) {#3};
    \node[anchor=east] at (236,\rowpos) {\ifnum#7=1\color{clBlue}\bfseries\fi #6};
    \draw[clBlue!70,line width=2.4pt] ({155+(#4-500)*.029},\rowpos) -- ({155+(#5-500)*.029},\rowpos);
    \draw[clInk,line width=.62pt] ({155+(#3-500)*.029},{\rowpos-1.9}) -- ++(0,3.8);
  \end{scope}}
\input{paper/gen/ladder-cost-rows}
\foreach \offset in {0,249}{
  \begin{scope}[xshift=\offset pt]
    \draw[clInk,line width=.6pt] (0,1)--(238,1) (0,230)--(238,230);
    \draw[clCloud,line width=.35pt] (0,19)--(238,19);
    \node[anchor=east,font=\footnotesize\bfseries] at (10,10.8) {\#};
    \node[anchor=west,font=\footnotesize\bfseries] at (13.5,10.8) {Entry};
    \node[anchor=east,font=\footnotesize\bfseries] at (152.3,10.8) {Rating};
    \node[anchor=east,font=\footnotesize\bfseries] at (236,10.8) {Cost};
    \foreach \xx in {155,169.5,184,198.5,213}{
      \draw[clCloud,opacity=.32,line width=.24pt] (\xx,19)--(\xx,230);}
    \node[font=\scriptsize,text=clCloud] at (169.5,10.8) {1000};
    \node[font=\scriptsize,text=clCloud] at (198.5,10.8) {2000};
    \foreach \linepos in {5,10,15,20}{
      \draw[clPale,line width=.24pt] (0,{20.15+9.5*\linepos}) -- (238,{20.15+9.5*\linepos});}
  \end{scope}}
\end{tikzpicture}
\endgroup
\end{table*}

\section{Task Difficulty and Model Performance}
\label{sec:results}
We examine how solver strength relates to task difficulty and what it costs to compare models.

\subsection{The Series Ladder}
\label{sec:ladderresult}
Table~\ref{tab:cost-ladder} puts \SerEntrants{} entries on a common scale. Of the \SerPairsAll{} pairs, 366 never met in a tournament. Returning entries let us compare them (Section~\ref{sec:placement}).

The 95\% interval for the rating difference excludes zero for \SerOrderedTasks{} pairs when we resample tasks and \SerOrderedFamilies{} when we resample families. These intervals are unadjusted for selection or multiple comparisons.

The median interval half-width more than doubled from \SerWidthMedian{} points for tasks to \SerWidthFamilyMedian{} for families. Resampling authors or developers gave \SerWidthAuthors{} and \SerWidthDevelopers{} points (Table~\ref{tab:units}).$^\dagger$

GPT-6.2 Astra high (\SerAstraNew{}), Gemini 4 Neon high (\SerNeon{}) and GPT-6 Astra high (\SerAstraOld{}) lead the ladder. Under both resampling schemes, the 95\% intervals for all three pairwise differences include zero. Both schemes distinguish each leader from every entry ranked fifth or lower.

\subsection{Solver Strength and Task Difficulty}
\label{sec:level}
\begin{figure}[t]
\centering
\begingroup
\definecolor{levelInk}{HTML}{142E44}
\definecolor{levelBlue}{HTML}{185377}
\definecolor{levelTick}{HTML}{324E63}
\definecolor{levelGrid}{HTML}{C8D6DE}
\definecolor{levelBack}{HTML}{F7FAFC}
\definecolor{levelRed}{HTML}{A33C2B}
\newcommand{\levelX}[1]{((#1-500)/1900*63.3)}
\newcommand{\levelY}[1]{(127-(#1-540)/1200*103)}
\newcommand{\levelFit}[4]{%
  \draw[levelTick!58,line width=.58bp]
    ({\levelX{#1}},{\levelY{#2}}) -- ({\levelX{#3}},{\levelY{#4}});
}
\newcommand{\levelPanel}[6]{%
  \begin{scope}[shift={({29+69.7*(#1-1)},0)}]
    \node[font=\fontsize{8.8bp}{10bp}\selectfont\bfseries,text=levelInk] at (31.65,5.5) {Tournament #1};
    \node[font=\fontsize{8bp}{9bp}\selectfont,text=levelTick] at (31.65,16) {$\rho=#2$\enspace $n=#3$};
    \fill[levelBack] (0,24) rectangle (63.3,127);
    \foreach \tick in {600,900,1200,1500,1700}{
      \draw[levelGrid,line width=.34bp] (0,{\levelY{\tick}}) -- (63.3,{\levelY{\tick}});
      \ifnum#1=1
        \node[anchor=east] at (-3,{\levelY{\tick}}) {\tick};
      \fi
    }
    \foreach \tick in {800,1500,2200}{
      \draw[levelGrid,line width=.34bp] ({\levelX{\tick}},24) -- ({\levelX{\tick}},127);
      \node at ({\levelX{\tick}},133.6) {\tick};
    }
    \draw[levelTick!70,line width=.48bp] (0,24) rectangle (63.3,127);
    #6%
    \foreach \rating/\difficulty in {#4}{
      \fill[levelBack] ({\levelX{\rating}},{\levelY{\difficulty}}) circle[radius=1.77bp];
    }
    \foreach \rating/\difficulty in {#4}{
      \filldraw[fill=levelBlue,draw=levelBlue,line width=.44bp,fill opacity=.48,draw opacity=.95]
        ({\levelX{\rating}},{\levelY{\difficulty}}) circle[radius=1.77bp];
    }
    \foreach \rating/\difficulty in {#5}{
      \filldraw[fill=levelRed!82,draw=levelRed,line width=.4bp]
        ({\levelX{\rating}},{\levelY{\difficulty}-2.4}) -- ++(2.4,2.4) -- ++(-2.4,2.4) -- ++(-2.4,-2.4) -- cycle;
    }
  \end{scope}%
}
\resizebox{\linewidth}{!}{%
\begin{tikzpicture}[x=1bp,y=-1bp,inner sep=0pt,outer sep=0pt,line cap=round,
                     font=\fontsize{7.35bp}{8bp}\selectfont,text=levelTick]
\path[use as bounding box] (0,0) rectangle (234,153);
\node[rotate=90,font=\fontsize{8.8bp}{10bp}\selectfont,text=levelInk] at (5,75.5) {Median task difficulty};
\node[font=\fontsize{8.8bp}{10bp}\selectfont,text=levelInk] at (130.5,147) {Solver rating on other entries' tasks};
\levelPanel{1}{\TOneLevelRho}{25}
  {1802.987/1305.712, 1794.931/1356.186, 1793.629/1356.080, 1690.912/1307.838,
   1626.780/1255.204, 1621.533/1255.036, 1586.726/1256.353, 1567.210/1226.314,
   1491.753/1129.061, 1436.091/1264.119, 1426.746/1292.724, 1401.949/1133.655,
   1384.922/1051.542, 1320.167/1139.674, 1308.818/1211.634, 1305.340/1140.702,
   1298.117/1057.461, 1011.145/1090.729, 844.408/735.131, 773.165/909.861,
   659.418/1030.796}
  {2297.418/1622.797, 2160.400/1623.743, 1998.980/1535.771, 1856.542/1493.682}
  {\levelFit{659.418}{835.396}{2297.418}{1608.288}}
\levelPanel{2}{\TTwoLevelRho}{20}
  {1780.735/1293.471, 1664.847/1296.331, 1625.801/1231.058, 1602.688/1231.797,
   1557.690/1027.616, 1542.998/1073.052, 1538.556/964.608, 1530.334/1073.270,
   1403.046/898.482, 1313.010/975.032, 1298.807/819.416, 1277.434/978.180,
   1179.901/989.759, 1075.132/846.358, 1043.080/852.789, 659.658/718.349}
  {2072.684/1407.086, 1985.274/1462.252, 1934.239/1408.430, 1912.132/1351.618}
  {\levelFit{659.658}{604.372}{2072.684}{1429.366}}
\levelPanel{3}{\TThreeLevelRho}{19}
  {1755.928/1231.180, 1753.253/1302.154, 1659.548/1233.378, 1658.212/1292.747,
   1603.778/1072.265, 1515.534/1239.921, 1454.225/977.366, 1442.188/977.887,
   1379.525/981.023, 1327.590/983.757, 1171.816/999.066, 1107.447/875.294,
   987.204/897.839, 984.076/897.406, 970.902/900.111}
  {1971.185/1298.894, 1959.722/1298.885, 1921.568/1347.883, 1835.413/1300.262}
  {\levelFit{970.902}{858.353}{1971.185}{1337.775}}
\end{tikzpicture}%
}
\endgroup
\caption{Each point represents one entry. We centre ratings and fit a least-squares line per tournament. In all three, four of the top five solvers also ranked in the top five by median task difficulty (red diamonds). Two diamonds overlap in the third panel.$^\dagger$}
\label{fig:level}
\end{figure}
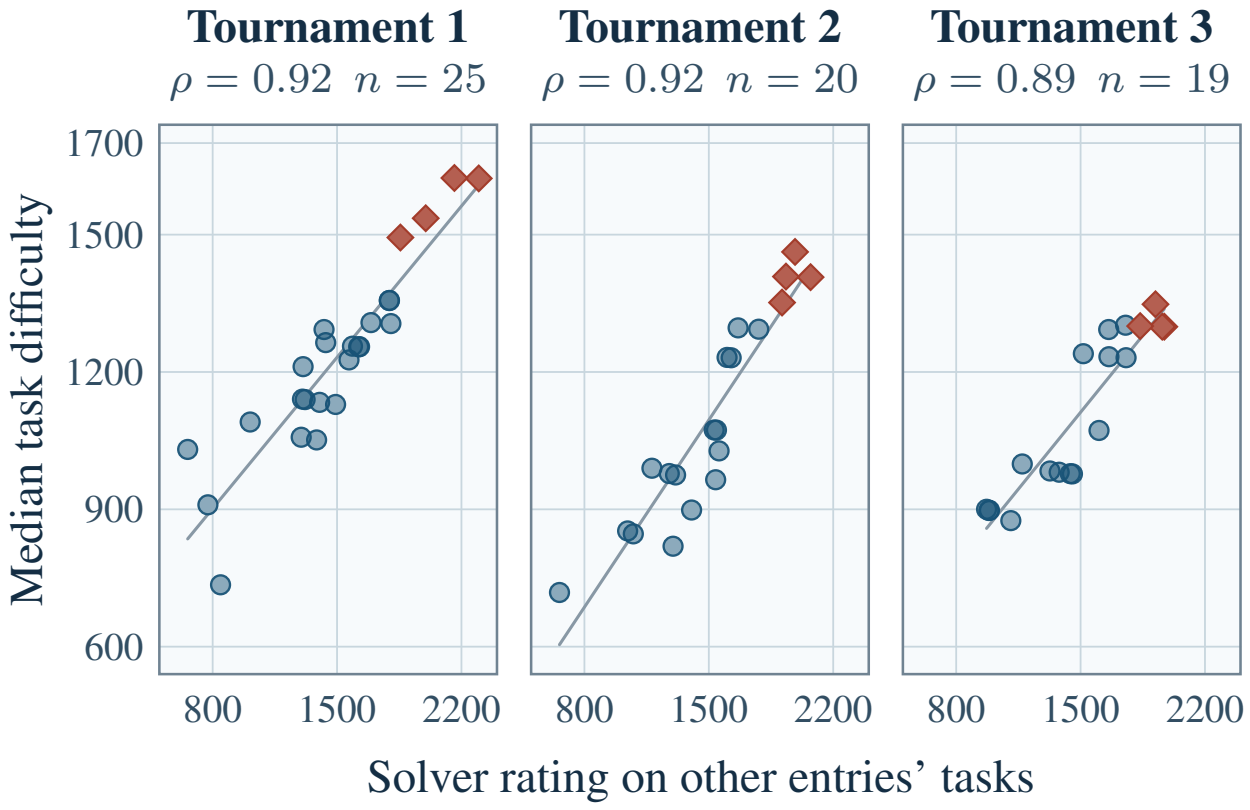
Stronger solvers wrote harder tasks in each tournament (Figure~\ref{fig:level}). We rank authors by the median difficulty of their tasks. To estimate task difficulty, we hold solver ratings fixed at their values for the full tournament. We omit the author's own attempt and count each failure by another entry as a win for the task (Appendix~\ref{app:policy}). To rank solvers, we refit each entry's rating without the tasks it wrote.

Spearman correlations were \TOneLevelRho{} (\TOneLevelRhoLow{} to \TOneLevelRhoHigh), \TTwoLevelRho{} (\TTwoLevelRhoLow{} to \TTwoLevelRhoHigh) and \TThreeLevelRho{} (\TThreeLevelRhoLow{} to \TThreeLevelRhoHigh). Using peer failure rates within families gives 0.94, 0.97 and 0.93 (Appendix~\ref{app:sensitivity}).$^\dagger$

For the fixed panel of four entries in all three tournaments, mean accuracy on other models' tasks fell from 94.7\% to 92.2\% and then barely changed (92.0\%). Yet the share of tasks that distinguished at least one pair kept rising (13.8\%, 18.9\% and 23.1\%). Both measures weight families equally.$^\dagger$

\textbf{Judging difficulty.}
On scored tasks, home solvers succeeded on 78\%, 86\% and 87\% of graded attempts, well above the 50\% target. The reward favours success rates above 50\% for authors stronger than all their peers (Proposition~\ref{prop:midpoint}). Authors also underestimated the empirical success rates of their peers. In tournament three, they predicted that 27\% of peers would solve the average scored task. The observed share was 77\%.

In a follow-up, all \FcEntries{} entries underestimated their own success on tasks by others. They predicted a mean success rate of \FcMean{} and achieved \FcSolved{} (Appendix~\ref{app:policy}).

\textbf{Did the warm-up help?}
Two warm-up slots captured most of the drop in peer accuracy in one pilot. The second pilot showed no reduction in peer accuracy. In a planned control, eight authors repeated 80 sequences without a warm-up. Peers solved \CtlOthersWith\% of scored tasks with a warm-up and \CtlOthersWithout\% without. The difference favours a warm-up (\CtlDiff{} percentage points), but the 95\% interval includes zero (\CtlLow{} to \CtlHigh{}, Appendix~\ref{app:control}).

\textbf{Difficulty for the leaders.}
The winners solved \TTwoTopSolved--\TOneTopSolved\% of scored tasks. In tournament three, 210 of \TThreeTasks{} tasks accounted for all 909 decisive comparisons among the five highest-rated entries.$^\dagger$ On the remaining tasks, no two of the five received different grades. Although the winners of tournaments one and three each solved about 98\% of their tasks, the winner beat the runner-up 45 to 21 on decisive tasks in the first tournament and 31 to 28 in the third.

\subsection{Peer-Written Tasks and Hand-Built Generators}
\label{sec:generated}
Peer-written tasks varied more in difficulty within families and showed differences in style between authors.$^\dagger$ Tuning hand-built generators to a panel yielded more decisive comparisons per task among its leaders.

We compared ten entries from tournament one on \GenAuthTasks{} peer tasks, \GenShipTasks{} generated at default tiers and \GenTuneTasks{} at tiers tuned to the panel, across all \OpsFamilies{} families (Appendix~\ref{app:generated}).

\textbf{Variation within families.$^\dagger$}
Within families, the fraction of the ten entries solving a task had a standard deviation of \GenAuthSpread{} for peer tasks and \GenShipSpread{} for both generator settings. The most similar task in the same family came from the same author in \GenStyleSame\% of cases, versus \GenStyleChance\% by chance. Authors appear to favour different constructions, though the similarity measure also captures formatting.

\textbf{Adjusting difficulty.}
Authors could adjust tasks as they received feedback. Among the five leaders, the \GenByLeadersTasks{} tasks they wrote yielded \GenByLeaders{} decisive comparisons per task, versus \GenByOthers{} for the \GenByOthersTasks{} tasks by other entries.$^\dagger$

\textbf{Comparisons per task and per dollar.}
Among the five leaders, peer tasks yielded \GenAuthLeaders{} decisive comparisons per task, default generators \GenShipLeaders{} and tuned generators \GenTuneLeaders{}. Tuned tasks drew over three times as many output tokens per attempt as peer tasks.$^\dagger$ At list prices the yields per \$100 were \GenAuthPerHundred{}, \GenShipPerHundred{} and \GenTunePerHundred{}, charging all \$\GenTuningCost{} of tuning to \GenTuneTasks{} tasks. At the budget spent on peer tasks, reusing the tuned tiers at their observed marginal cost and yield would give about 47 comparisons per \$100.$^\dagger$

For the entries ranked first and third to sixth in tournament three, peer tasks yielded 0.64 games per task and tuned tasks 1.92.$^\dagger$ The two high-effort Astra entries split their 30 decisive games 17 to 13. Despite the higher yield, no pair separated on tuned tasks after correction.

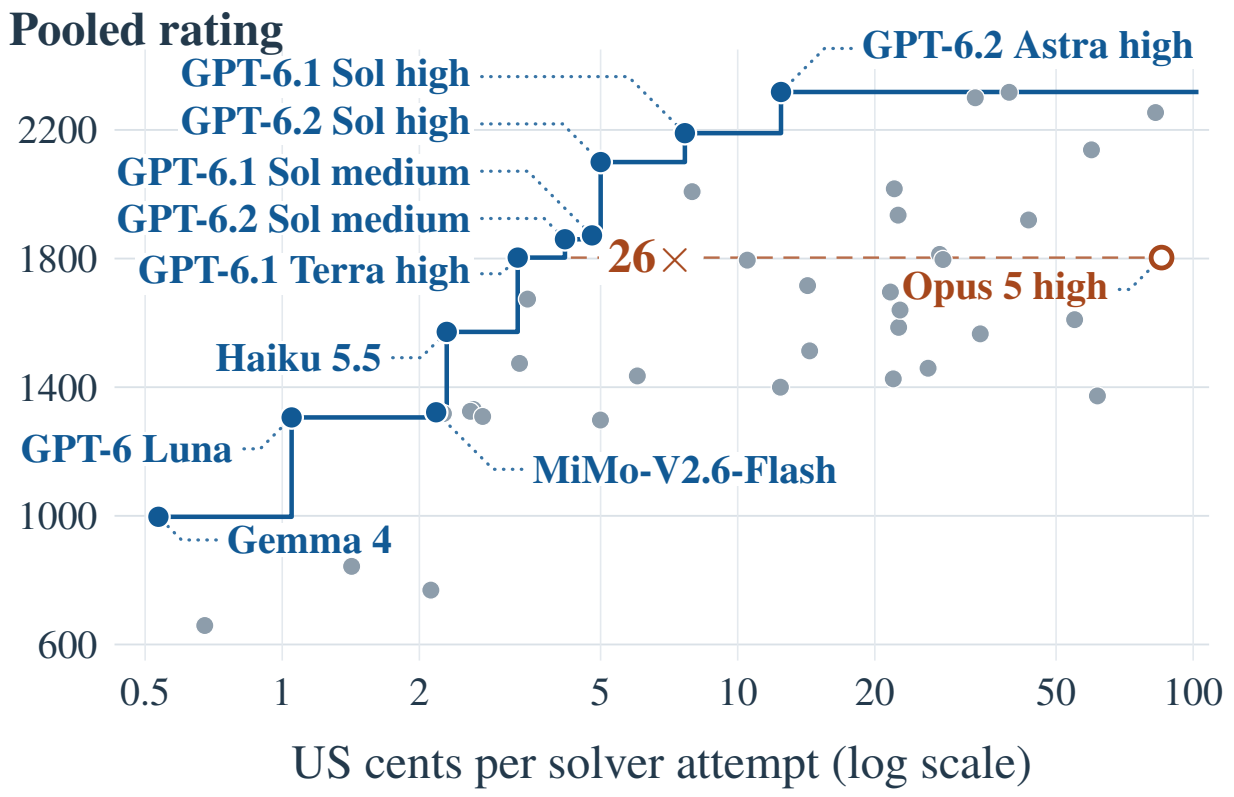
\begin{figure}[t]
\centering
\begingroup%
\definecolor{clBlue}{HTML}{115994}%
\definecolor{clInk}{HTML}{23394B}%
\definecolor{clCloud}{HTML}{748798}%
\definecolor{clPale}{HTML}{DAE1E7}%
\definecolor{clRed}{HTML}{A6471C}%
\begin{tikzpicture}[x=1pt,y=1pt,inner sep=0pt,font=\fontsize{7.5}{8}\selectfont,text=clInk]
\path[use as bounding box] (0,0) rectangle (234,147);
\draw[clPale,line width=.35pt] (24.00,29.03) -- (230.00,29.03);\node[left] at (21.00,29.03) {600};
\draw[clPale,line width=.35pt] (24.00,53.24) -- (230.00,53.24);\node[left] at (21.00,53.24) {1000};
\draw[clPale,line width=.35pt] (24.00,77.45) -- (230.00,77.45);\node[left] at (21.00,77.45) {1400};
\draw[clPale,line width=.35pt] (24.00,101.66) -- (230.00,101.66);\node[left] at (21.00,101.66) {1800};
\draw[clPale,line width=.35pt] (24.00,125.87) -- (230.00,125.87);\node[left] at (21.00,125.87) {2200};
\draw[clPale!72,line width=.3pt] (29.76,26.00) -- (29.76,141.00);\node[below] at (29.76,23.00) {0.5};
\draw[clPale!72,line width=.3pt] (55.56,26.00) -- (55.56,141.00);\node[below] at (55.56,23.00) {1};
\draw[clPale!72,line width=.3pt] (81.37,26.00) -- (81.37,141.00);\node[below] at (81.37,23.00) {2};
\draw[clPale!72,line width=.3pt] (115.48,26.00) -- (115.48,141.00);\node[below] at (115.48,23.00) {5};
\draw[clPale!72,line width=.3pt] (141.28,26.00) -- (141.28,141.00);\node[below] at (141.28,23.00) {10};
\draw[clPale!72,line width=.3pt] (167.09,26.00) -- (167.09,141.00);\node[below] at (167.09,23.00) {20};
\draw[clPale!72,line width=.3pt] (201.20,26.00) -- (201.20,141.00);\node[below] at (201.20,23.00) {50};
\draw[clPale!72,line width=.3pt] (227.00,26.00) -- (227.00,141.00);\node[below] at (227.00,23.00) {100};
\node[anchor=west,font=\footnotesize\bfseries] at (4,144) {Pooled rating};
\node[font=\footnotesize] at (127,6) {US cents per solver attempt (log scale)};
\draw[clRed!80,line width=.45pt,densely dashed] (99.88,101.84) -- (221.05,101.84);
\node[text=clRed,font=\footnotesize\bfseries,fill=white,inner sep=1.6pt] at (125.00,101.84) {26$\times$};
\draw[clBlue,line width=.85pt,line join=round] (32.26,53.06) -| (57.33,71.76) -| (84.53,72.73) -| (86.52,87.86) -| (99.88,101.84) -| (108.77,105.29) -| (113.86,106.02) -| (115.49,119.82) -| (131.34,125.26) -| (149.43,133.01) -- (228.00,133.01);
\filldraw[fill=clCloud!82,draw=white,line width=.25pt] (204.69,90.16) circle (1.72pt);
\filldraw[fill=clCloud!82,draw=white,line width=.25pt] (192.37,132.95) circle (1.72pt);
\filldraw[fill=clCloud!82,draw=white,line width=.25pt] (171.57,88.71) circle (1.72pt);
\filldraw[fill=clCloud!82,draw=white,line width=.25pt] (185.99,131.92) circle (1.72pt);
\filldraw[fill=clCloud!82,draw=white,line width=.25pt] (219.92,129.14) circle (1.72pt);
\filldraw[fill=clCloud!82,draw=white,line width=.25pt] (186.93,87.49) circle (1.72pt);
\filldraw[fill=clCloud!82,draw=white,line width=.25pt] (154.82,84.29) circle (1.72pt);
\filldraw[fill=clCloud!82,draw=white,line width=.25pt] (207.86,122.12) circle (1.72pt);
\filldraw[fill=clCloud!82,draw=white,line width=.25pt] (100.22,81.93) circle (1.72pt);
\filldraw[fill=clCloud!82,draw=white,line width=.25pt] (177.11,81.02) circle (1.72pt);
\filldraw[fill=clCloud!82,draw=white,line width=.25pt] (170.75,114.79) circle (1.72pt);
\filldraw[fill=clCloud!82,draw=white,line width=.25pt] (122.39,79.57) circle (1.72pt);
\filldraw[fill=clCloud!82,draw=white,line width=.25pt] (132.70,114.25) circle (1.72pt);
\filldraw[fill=clCloud!82,draw=white,line width=.25pt] (170.56,79.02) circle (1.72pt);
\filldraw[fill=clCloud!82,draw=white,line width=.25pt] (171.47,109.83) circle (1.72pt);
\filldraw[fill=clCloud!82,draw=white,line width=.25pt] (149.32,77.45) circle (1.72pt);
\filldraw[fill=clCloud!82,draw=white,line width=.25pt] (196.02,108.92) circle (1.72pt);
\filldraw[fill=clCloud!82,draw=white,line width=.25pt] (208.98,75.81) circle (1.72pt);
\filldraw[fill=clCloud!82,draw=white,line width=.25pt] (91.53,73.27) circle (1.72pt);
\filldraw[fill=clCloud!82,draw=white,line width=.25pt] (90.98,72.91) circle (1.72pt);
\filldraw[fill=clCloud!82,draw=white,line width=.25pt] (179.27,102.44) circle (1.72pt);
\filldraw[fill=clCloud!82,draw=white,line width=.25pt] (85.90,72.48) circle (1.72pt);
\filldraw[fill=clCloud!82,draw=white,line width=.25pt] (93.28,71.94) circle (1.72pt);
\filldraw[fill=clCloud!82,draw=white,line width=.25pt] (179.91,101.48) circle (1.72pt);
\filldraw[fill=clCloud!82,draw=white,line width=.25pt] (143.08,101.36) circle (1.72pt);
\filldraw[fill=clCloud!82,draw=white,line width=.25pt] (115.45,71.27) circle (1.72pt);
\filldraw[fill=clCloud!82,draw=white,line width=.25pt] (154.43,96.57) circle (1.72pt);
\filldraw[fill=clCloud!82,draw=white,line width=.25pt] (170.02,95.36) circle (1.72pt);
\filldraw[fill=clCloud!82,draw=white,line width=.25pt] (68.62,43.73) circle (1.72pt);
\filldraw[fill=clCloud!82,draw=white,line width=.25pt] (101.73,94.03) circle (1.72pt);
\filldraw[fill=clCloud!82,draw=white,line width=.25pt] (83.53,39.26) circle (1.72pt);
\filldraw[fill=clCloud!82,draw=white,line width=.25pt] (171.83,91.97) circle (1.72pt);
\filldraw[fill=clCloud!82,draw=white,line width=.25pt] (40.98,32.60) circle (1.72pt);
\tikzset{guide/.style={draw=clBlue!83,line cap=round,line width=.62pt,dash pattern=on 0pt off 1.58pt}}
\draw[guide] (162.65,141.20) -- (157.62,141.20) -- (149.43,133.01);
\node[anchor=west,text=clBlue,fill=white,inner sep=.52pt,font=\fontsize{7.5}{8}\selectfont\bfseries] at (164.00,141.20) {GPT-6.2 Astra high};
\draw[guide] (213.10,95.85) -- (215.06,95.85) -- (221.05,101.84);
\node[anchor=east,text=clRed,inner sep=.52pt,font=\fontsize{7.5}{8}\selectfont\bfseries] at (211.75,95.85) {Opus 5 high};
\draw[guide] (93.10,135.90) -- (120.70,135.90) -- (131.34,125.26);
\node[anchor=east,text=clBlue,fill=white,inner sep=.52pt,font=\fontsize{7.5}{8}\selectfont\bfseries] at (91.75,135.90) {GPT-6.1 Sol high};
\draw[guide] (93.10,127.00) -- (108.31,127.00) -- (115.49,119.82);
\node[anchor=east,text=clBlue,fill=white,inner sep=.52pt,font=\fontsize{7.5}{8}\selectfont\bfseries] at (91.75,127.00) {GPT-6.2 Sol high};
\draw[guide] (93.10,118.10) -- (101.78,118.10) -- (113.86,106.02);
\node[anchor=east,text=clBlue,fill=white,inner sep=.52pt,font=\fontsize{7.5}{8}\selectfont\bfseries] at (91.75,118.10) {GPT-6.1 Sol medium};
\draw[guide] (93.10,109.20) -- (104.86,109.20) -- (108.77,105.29);
\node[anchor=east,text=clBlue,fill=white,inner sep=.52pt,font=\fontsize{7.5}{8}\selectfont\bfseries] at (91.75,109.20) {GPT-6.2 Sol medium};
\draw[guide] (93.10,98.80) -- (96.84,98.80) -- (99.88,101.84);
\node[anchor=east,text=clBlue,fill=white,inner sep=.52pt,font=\fontsize{7.5}{8}\selectfont\bfseries] at (91.75,98.80) {GPT-6.1 Terra high};
\draw[guide] (76.35,83.00) -- (81.66,83.00) -- (86.52,87.86);
\node[anchor=east,text=clBlue,fill=white,inner sep=.52pt,font=\fontsize{7.5}{8}\selectfont\bfseries] at (75.00,83.00) {Haiku 5.5};
\draw[guide] (48.35,65.85) -- (51.42,65.85) -- (57.33,71.76);
\node[anchor=east,text=clBlue,fill=white,inner sep=.52pt,font=\fontsize{7.5}{8}\selectfont\bfseries] at (47.00,65.85) {GPT-6 Luna};
\draw[guide] (43.15,48.70) -- (36.62,48.70) -- (32.26,53.06);
\node[anchor=west,text=clBlue,fill=white,inner sep=.52pt,font=\fontsize{7.5}{8}\selectfont\bfseries] at (44.50,48.70) {Gemma 4};
\draw[guide] (100.65,62.00) -- (95.26,62.00) -- (84.53,72.73);
\node[anchor=west,text=clBlue,fill=white,inner sep=.52pt,font=\fontsize{7.5}{8}\selectfont\bfseries] at (102.00,62.00) {MiMo-V2.6-Flash};
\filldraw[fill=clBlue,draw=white,line width=.42pt] (32.26,53.06) circle (2.12pt);
\filldraw[fill=clBlue,draw=white,line width=.42pt] (57.33,71.76) circle (2.12pt);
\filldraw[fill=clBlue,draw=white,line width=.42pt] (84.53,72.73) circle (2.12pt);
\filldraw[fill=clBlue,draw=white,line width=.42pt] (86.52,87.86) circle (2.12pt);
\filldraw[fill=clBlue,draw=white,line width=.42pt] (99.88,101.84) circle (2.12pt);
\filldraw[fill=clBlue,draw=white,line width=.42pt] (108.77,105.29) circle (2.12pt);
\filldraw[fill=clBlue,draw=white,line width=.42pt] (113.86,106.02) circle (2.12pt);
\filldraw[fill=clBlue,draw=white,line width=.42pt] (115.49,119.82) circle (2.12pt);
\filldraw[fill=clBlue,draw=white,line width=.42pt] (131.34,125.26) circle (2.12pt);
\filldraw[fill=clBlue,draw=white,line width=.42pt] (149.43,133.01) circle (2.12pt);
\filldraw[fill=white,draw=clRed,line width=.9pt] (221.05,101.84) circle (1.96pt);
\end{tikzpicture}\endgroup
\caption{Pooled rating against estimated cost for all \SerEntrants{} entries.$^\dagger$ The blue steps show the highest rating at each budget. At the same rounded rating, Opus 5 high costs 26 times as much per attempt as GPT-6.1 Terra high.}
\label{fig:price}
\end{figure}

\subsection{Computational Cost of Evaluation}
\label{sec:cost}
Ten entries lie on the \href{https://frontierladder.ai/frontier.html}{Pareto frontier}{} in Figure~\ref{fig:price}.$^\dagger$ At four US cents per attempt, GPT-6.1 Terra high leads. At eight cents, GPT-6.1 Sol high leads.

The frontier uses point estimates of cost and rating. Both Sol releases qualify at both effort settings. They cost the same per token, but GPT-6.2 Sol uses fewer output tokens per attempt and GPT-6.1 Sol scores higher.

We used prices from 15 December 2026 and adjusted token counts to tournament three's task mix (Appendix~\ref{app:sensitivity}). For open weights, replacing lower-quartile host prices with medians leaves the frontier unchanged. Using minimum prices replaces two entries.

\section{Reliability and Validity of the Rankings}
\label{sec:reliability}
We test whether rankings hold across tasks, predict later tournament results and agree with external measures.

\subsection{Rating Stability and Calibration}
\label{sec:stable}
Ratings give a stable ordering. Win probabilities from rating gaps are less reliable.
Random halves of the tasks give median rank correlations of \TOneHalvesTask{}, \TTwoHalvesTask{} and \TThreeHalvesTask{}. Splitting by whole families gives \TOneHalvesFamily{} in each tournament. Among the top six alone, task splits give \TOneHalvesTopSix{}, \TTwoHalvesTopSix{} and \TThreeHalvesTopSix{}.$^\dagger$ On 400 repeated tasks, agreement with an entry's own earlier answers ranges from \SecondMidSame\% to \SecondTopSame\% (Table~\ref{tab:second}).

We held out one family at a time. The higher-rated entry won \TOneHeldOut\%, \TTwoHeldOut\% and \TThreeHeldOut\% of held-out games. Within each bin of predicted win probabilities, we compared the mean prediction with the observed win rate. The largest calibration gaps were \TOneOffset{}, \TTwoOffset{} and \TThreeOffset{}. Only the first tournament met our target of at most 0.05 (Table~\ref{tab:marks}).

\textbf{Does writing confer an advantage?}
We find little evidence of a systematic home advantage. On their own tasks authors win \TOneOwnWon{}, \TTwoOwnWon{} and \TThreeOwnWon{} games. Ratings fitted without those tasks predict \TOneOwnExpected{}, \TTwoOwnExpected{} and \TThreeOwnExpected{} ($z=\TOneOwnZ$, $\TTwoOwnZ$ and $\TThreeOwnZ$, clustering by author). We detect little average advantage for another effort of the same model ($z=\RelModelZ$) or another model from the same developer ($z=\RelDeveloperZ$).$^\dagger$

Aggregate rank stability can obscure substantial changes in individual pairwise comparisons. The two most represented developers supplied \TOneTwoDevShare\%, \TTwoTwoDevShare\% and \TThreeTwoDevShare\% of the tasks. Dropping their tasks while retaining every solver gives a rank correlation of 0.995 with the full ladder. Yet Gemini 4 Neon high goes from one point behind GPT-6.2 Astra high to 178 points ahead. The smaller sample and changed task mix preclude attributing the shift to favouritism (Appendix~\ref{app:sensitivity}).$^\dagger$

\textbf{Does difficulty cancel?}
Ratings across the five operations agree closely after correction for measurement noise (mean Pearson correlations \TOneOpsAgreement{}, \TTwoOpsAgreement{} and \TThreeOpsAgreement{}; Appendix~\ref{app:marks}). A stricter test compares fits on the harder and easier halves of tasks against simulations under the logistic model. The slopes of hard on easy ratings are \TOneCancelSlope{}, \TTwoCancelSlope{} and \TThreeCancelSlope{}. The second exceeds its simulated 95\% range (\TTwoCancelLow{} to \TTwoCancelHigh). All three rank correlations (\TOneCancelRho{}, \TTwoCancelRho{}, \TThreeCancelRho{}) fall below their simulated ranges (lower ends \TOneCancelRhoLow{}, \TTwoCancelRhoLow{}, \TThreeCancelRhoLow{}). The order is similar, but some relative strengths vary with task difficulty.

\subsection{Comparability Across Tournaments}
\label{sec:placement}
\textbf{Predicting returning entries.$^\dagger$}
We used all previous tournaments to predict games among the ten returning entries. The higher-rated entry won \PredTwoWon\% of \PredTwoGames{} games in tournament two and \PredThreeWon\% of \PredThreeGames{} in tournament three. Earlier accuracy matched both rates. When the predicted win probability was below 0.75, the favourite won \PredTwoCloseWon\% of \PredTwoCloseGames{} and \PredThreeCloseWon\% of \PredThreeCloseGames{} games. Appendix~\ref{app:across} examines calibration and changes in individual pairs.

\textbf{Comparing entries that never met.$^\dagger$}
We hide each returner's current answers and authored tasks in turn and try to recover its head-to-head result against each newcomer. Raw accuracy compares the returner's earlier solve rate with the newcomer's current rate. Adjusted accuracy shifts the returner's earlier log odds of success by the mean change among the other nine returners. The pooled Bradley--Terry fit uses the same nine links.

\begin{table}[htbp]
\caption{Head-to-head majorities recovered for ten returning entries against ten newcomers in tournament two and nine in tournament three. Each pair counts once, regardless of the margin of victory.}
\label{tab:link}
\centering\small
\begin{tabular}{@{}lrrr@{}}
\toprule
Method & Second & Third & Total\\
\midrule
Raw accuracy & 90/100 & 86/90 & 176/190\\
Adjusted accuracy & 99/100 & 85/90 & 184/190\\
Bradley--Terry & 97/100 & 87/90 & 184/190\\
\bottomrule
\end{tabular}
\end{table}

Each method that links cohorts recovers eight more majorities than raw accuracy (Table~\ref{tab:link}). The two methods disagree on ten pairs and each gets five right (Appendix~\ref{app:sensitivity}). We use Bradley--Terry for the ladder because it puts all entries on one scale and estimates win probabilities for games.

\textbf{Placing newcomers.}
We provisionally ranked eight open-weight newcomers on 400 earlier tasks (364 for one text-only entry). Their order within each cohort matched the subsequent ladder. Individual ratings were less predictable. The mean absolute gap was \PlaceAbsGap{} points and only \PlaceInside{} of eight placement intervals covered the later rating (Table~\ref{tab:placement}).

\subsection{Testing Expected Performance Differences}
\label{sec:pairs}
Before seeing results we predicted which entry would do better in \PairsTotal{} comparisons (\PairsDistinct{} distinct pairs) based on effort, tier, size or release date. For example, we expected GPT-6 Astra to solve more tasks at high than at medium effort. In tournament one, high effort alone solved 78 tasks and medium effort alone solved 14. We exclude tasks written by either underlying model at any effort, apply two-sided sign tests to decisive tasks and adjust within each tournament using Holm's procedure \citep{holm}.

\PairsExpected{} comparisons favoured the expected entry and \PairsConfirmed{} passed the adjusted 0.05 threshold. All \PairsEffort{} effort comparisons, all \PairsTier{} tier comparisons and the size comparison passed. Only \PairsReleaseConfirmed{} of \PairsRelease{} release comparisons did. Both reversals involved newer releases and neither was significant. The sign test treats the outcomes of decisive tasks as independent. If an author repeats a construction that favours one solver, several wins may reflect the same advantage. The test can then overstate the evidence for a difference (Appendix~\ref{app:pairs}).

\subsection{Agreement with External Measures}
\label{sec:outside}
We compare the ladder with six external measures, retaining the higher tested effort for each model.
\begin{table}[b]
\caption{Rank correlations with external measures. Intervals resample models. Upper restricts the analysis to the higher-rated half of the matched models. $^\dagger$Exploratory.}
\label{tab:outside}
\centering\footnotesize
\setlength{\tabcolsep}{2.5pt}
\begin{tabular}{lrrcr}
\toprule
Measure & Models & $\rho$ & 95\% interval & Upper$^\dagger$ \\
\midrule
Artificial Analysis index & 34 & 0.92 & 0.79 to 0.97 & 0.90 \\
Epoch Capabilities Index & 29 & 0.95 & 0.87 to 0.98 & 0.86 \\
FrontierMath, Tier 4 & 28 & 0.91 & 0.77 to 0.97 & 0.87 \\
Arena, chat & 29 & 0.69 & 0.42 to 0.85 & 0.09 \\
Arena, agents$^\dagger$ & 28 & 0.87 & 0.74 to 0.93 & 0.68 \\
Arena, code$^\dagger$ & 34 & 0.89 & 0.78 to 0.94 & 0.74 \\
 
\bottomrule
\end{tabular}
\end{table}
Correlations range from \OutMath{} to \OutEpoch{} for the three capability measures and reach \OutArena{} for chat (Table~\ref{tab:outside}). The capability correlations remain high within the upper half (\OutEpochUpper{} to \OutBroadUpper). Differences in reasoning effort complicate interpretation of the chat correlations.

Only 11 of 29 chat matches have the same reported effort. On those 11 the correlation rises to 0.90.$^\dagger$ The mix of models and developers also changes. We cannot attribute the gap to human preferences alone (Appendix~\ref{app:sensitivity}).

\subsection{Sensitivity to the Resource Policy}
\label{sec:views}
\textbf{Missing replies.}
Providers sometimes stop a reply with a content filter. Counting these stops as failures would change each pooled rating by at most \SerViewShift{} points. Missing responses have a larger effect on the estimated ratings. In tournament three, \TThreeNeonMissing{} requests to Gemini 4 Neon high went unanswered even after two retries. Counting absent replies as failures would lower its pooled rating from \SerNeon{} to \SerNeonBound{}, moving it from second to fourth.

\textbf{Output limit.}
\emph{Turandot} measures whether a model can solve a task within 128,000 output tokens, including reasoning. Exhausting this budget without a valid answer therefore counts as a failure. Such cutoffs account for \TOneCapShare\%, \TTwoCapShare\% and \TThreeCapShare\% of failures. Omitting them preserves most of the order (rank correlations 0.996, 0.989 and 0.995), yet individual ratings shift by up to 80, 90 and 133 points across the three tournaments (Table~\ref{tab:policy}). The analysis does not estimate performance under a larger token allowance.

\section{Related Work}
\label{sec:related}
\textbf{Task authorship.}
The Token Games uses programming puzzles for pairwise duels \citep{p3,ttg}. SKATE asks models to predict program outputs and separates the setter's reward from the solver ranking \citep{skate}. MathDuels has models solve one another's mathematics problems and estimates both difficulty and ability with a Rasch model \citep{mathduels}. Turandot extends this line of work across five reasoning operations and uses returning models to maintain comparability across successive tournaments as both tasks and participants change. Other designs probe weaknesses interactively \citep{living}, reward challenges that divide a panel \citep{han}, or use human adjudication of critiques \citep{edge}. Competitions also span games \citep{zerosumeval}, software repair \citep{sweduel} and interactive environments \citep{envduels}. Turandot combines a common solve schedule with family-specific programs for both admission and grading. In each tournament, authors' ratings on tasks written by others correlated strongly with the difficulty of their own tasks (Section~\ref{sec:level}).

\textbf{Controlling task difficulty.}
People can challenge models directly \citep{dynabench}, maintain a rolling test \citep{livebench}, or design generators with verifiers \citep{dyval,nphardeval,reasoninggym,nppc}. Models can also generate evaluations for other systems \citep{modelwritten,lmexaminer,autobencher,benchbench}. Our author objective draws on asymmetric self-play and automatic curricula \citep{asymmetric,paired,absolutezero}. We use it for evaluation and compare model authors with hand-built generators in the same families. As in adversarial filtering \citep{swag,aflite}, cheap baselines screen proposals. Search difficulty can vary sharply at a fixed size \citep{cheeseman,mitchell}, while larger instances alone can tax compositional reasoning \citep{faithfate,zebralogic,illusion}. The gates therefore test specific shortcuts.

\textbf{Interpreting model ratings.}
Benchmark validity depends on a precise definition of the target construct \citep{constructvalidity}. Arena fits pairwise ratings to human preferences \citep{bt,chatbotarena}. We compare program-graded outcomes, using the pairwise conditional argument for Rasch models \citep{rasch,choppin,zwinderman}. This connects work on item difficulty \citep{tinybench}, ranking from dense evaluations \citep{scorio} and evaluation with differing opponents \citep{nash}. Earlier ratings predicted the winner of most decisive comparisons between returning entries, though relative strengths varied with task difficulty (Sections~\ref{sec:stable} and~\ref{sec:placement}).

\section{Discussion and Limitations}
\label{sec:discussion}
\textbf{Comparing two entries.$^\dagger$}
GPT-6.1 Terra high and Claude Opus 5 high both score 1803 points after rounding. Resampling families gives a 95\% interval of $-73$ to $79$ points for the difference (Terra minus Opus). An attempt costs an estimated 3.29 cents for Terra and 85.24 cents for Opus, a 26-fold difference. Given the uncertainty in their relative ratings, cost may guide deployment (Table~\ref{tab:cost-ladder}).

Refitting the \href{https://frontierladder.ai/}{ladder}{} for each reasoning operation reveals a difference that the pooled rating hides. Terra leads Opus by 137 points in planning and trails by 102 in induction. Each operation covers few families, so these contrasts suggest which tasks to try before choosing a model.

\textbf{Can the benchmark keep pace?}
Following family specification, participating models generated all \SerTasks{} scored tasks. Whether they can set harder problems than human experts remains open. Solvers may learn a general procedure for a family, or authors may reach the limits of what its referee can check. We used the four entries that played throughout as a fixed panel. In each tournament, entries that solved more of the panel's problems tended to write problems the panel found harder (rank correlations of 0.66, 0.86 and 0.82, Appendix~\ref{app:sensitivity}).$^\dagger$ The observed association supports model-generated task renewal within this fixed set of reasoning families.\looseness=-1

\section*{Impact Statement}
As language models improve, researchers may find it increasingly difficult to write problems that expose the limits of those models. Turandot enables evaluated models to generate tasks for subsequent model evaluations. Where answers can be checked by program, researchers can then concentrate on designing families of problems and deciding which abilities a test should cover.

The choice of task families can influence which capabilities model developers prioritise. Keeping those rules private limits exposure through training data but makes omissions and grading errors harder for others to detect. We publish runnable demonstrations and report how ratings vary across families. The evaluation also consumes substantial resources. Reporting costs alongside ratings can help users identify less expensive models to test for their own needs. The tasks involve no human participants or personal data. Providers see the requests they serve.

\section*{AI Disclosure Statement}
Language models propose and solve the tasks. Several language model agents checked a sample of grades against the written rules (Appendix~\ref{app:protocol}). The authors used Claude Fable 5.2, GPT-6.2 Astra and GPT-6.3 Astra to assist with implementation, family audits, exploratory analysis, literature search and writing. The authors developed the research idea, directed the work and checked the original code, analyses and references. They take responsibility for the content.

\newpage
\appendix
\onecolumn
\section*{Guide to the Appendices}
\newcommand{\appitem}[2]{\hyperref[#1]{\ref*{#1}.\enspace #2}\dotfill\pageref{#1}}
\noindent\begin{minipage}[t]{.48\linewidth}
\appitem{app:protocol}{Protocol and grading checks}\\
\appitem{app:proofs}{Score and rating derivations}\\
\appitem{app:operations}{Reasoning operations}\\
\appitem{app:demo}{Five demonstration families}\\
\appitem{app:entries}{Entries and release cohorts}\\
\appitem{app:results}{Ratings and intervals}\\
\appitem{app:pairs}{Expected differences}
\end{minipage}\hfill
\begin{minipage}[t]{.48\linewidth}
\appitem{app:marks}{Planned tests and outcomes}\\
\appitem{app:across}{Transfer and retests}\\
\appitem{app:policy}{Admission, budgets and forecasts}\\
\appitem{app:generated}{Generator comparison}\\
\appitem{app:control}{Warm-up pilot and control}\\
\appitem{app:sensitivity}{Sensitivity and reuse}
\end{minipage}

\section{Protocol Details}
\label{app:protocol}
\paragraph{The author's request.}
Authors know each solver gets one tool-free attempt with only the task and solver instructions. We ask for the hardest task their fresh copy still has a moderate chance of solving and award one point for each peer it beats.

We provide the solver instructions, proposal format, gates and a sample of the author's earlier tasks and outcomes in that family. From the second slot we report how many tasks the home solver solved and ask the author to make each new task different in kind from its earlier ones and to adjust difficulty towards the 50\% target. Each request also names one of four suggestions for the family, such as varying the grid proportions in parcels.

\paragraph{Sequences and slots.}
All six slots share the same admission rules. Warm-up tasks are labelled \texttt{opening} in the supplement. A rejection, exhausted allowance, filter stop or absent reply consumes one attempt.

\paragraph{Qualification and replay.}
We check the output allowance and answer schema at each entry's registered effort. Before tournaments one and two we also tested image input, and Grok 4.7 high passed this test before the first and failed it before the second. Each frozen plan records entrants, families, sequences, seeds and runner source. Reconstructing requests from these plans and replaying admission and grading revealed no discrepancies. Replay cannot detect bugs shared with the runner.

\paragraph{Blinded checks of ranked grades.}
After the series, we drew four admitted scored tasks per family using a seed. Half were tasks on which a leading entry failed. We sampled up to six graded replies per task. The resulting 100 tasks had 528 sampled replies, 295 accepted and 233 rejected.

We assigned each family to one of six agents of Claude Fable 5.2, which also enters tournaments two and three. Each agent received the author and solver rules, the task as served, the reference answer and shuffled replies. We withheld the referee code, grades, entrant identities and tournament. Each agent wrote its own checkers, using exact search where optimality mattered. The checks addressed whether the task was well posed, whether the reference was correct and whether each reply met the rules, allowing alternative optima. The agents judged all 100 tasks well posed and confirmed all references, including 48 optima. Their verdicts agreed with all 528 grades under the intended rules. This deliberately balanced sample cannot estimate how often grades disagree across the series.

We then sampled 528 of the \SerSolves{} graded attempts uniformly without replacement. They spanned 507 tasks and all 25 families. Three replies also appeared in the first audit. Ten GPT-6.2 Astra agents at \texttt{xhigh} effort wrote checkers from the solver prompts, images and replies alone. We froze their verdicts before comparing them with the recorded grades. All 354 accepts and 174 rejects matched. The exact one-sided 95\% upper confidence bound on the fraction of these tournaments' grades that would disagree with this audit is 0.564\% (hypergeometric sampling). Neither audit examined rejected proposals.

Auditors and graders can still share an interpretation of ambiguous wording. Fable flagged one family's wording that left open whether a boundary value is allowed. Astra independently allowed it, as the grader did. In a separate check on the 30 replies sampled from that family, the stricter reading reversed 24 grades. Explicit wording would resolve the ambiguity.

\paragraph{Nominations.}
We ask for the model version, release link, reasoning setting and instructions for accessing the API or weights. We select models based on research value, access and capacity.

\paragraph{Selecting a roster.}
Remove entries that can no longer run or were registered for one tournament only. For $n$ eligible entries in rank order, choose $c$ such that $\sum_{p=1}^n\min(1,c/p)=r$, the number of returning places. Lay out consecutive half-open intervals of these lengths on $[0,r)$. A seeded uniform draw $u\in[0,1)$ selects the entries whose intervals contain $u,u+1,\ldots,u+r-1$. An interval has length at most one, so each entry can be selected at most once. We drew the rosters using the ranking that counts filter stops as failures. Gemini 4 Carbon high and Hydrogen high were registered only for tournament two. Their past games remain in the pooled fit.

\FloatBarrier
\section{Derivations}
\label{app:proofs}
\paragraph{Score identities.}
With complete grades, $\sum_{j\ne i}D_{ijt}=K Y_{it}-\sum_jY_{jt}$, taking all $Y_{it}=0$ on void slots. Subtracting the sums for $i$ and $j$ in Eq.~\eqref{eq:score} gives Eq.~\eqref{eq:margin}. Each pairwise majority thus follows the number solved. If a fraction $q_i<1$ of $i$'s comparisons lack at least one grade, including void slots, and $\bar S_i$ is $i$'s mean point (1, $\tfrac12$ or 0) over the remaining comparisons, then $S_i-\tfrac12=(1-q_i)(\bar S_i-\tfrac12)$. This convention cannot correct for selective missingness.

\paragraph{Proof of Proposition~\ref{prop:midpoint}.}
Let $p=\sigma(\beta_a-\theta)$ and $r_b=\exp(\beta_b-\beta_a)$. Peer $b$ fails with probability $(1-p)/(1-p+r_b p)$. Conditional independence gives the first expression below. Differentiating with respect to $p$ gives the other two.
\[
  w_b(p)=\frac{p(1-p)}{1-p+r_b p},\qquad
  w_b'(p)=\frac{(1-p)^2-r_b p^2}{(1-p+r_b p)^2},\qquad
  w_b''(p)=\frac{-2r_b}{(1-p+r_b p)^3}<0.
\]
Thus $w_b$ peaks at $p=1/(1+\sqrt{r_b})$, or $\theta=m_b$. The expected total reward, $\sum_b w_b(p)$, is strictly concave in $p$. Its derivative is positive below the smallest individual optimum in $p$ and negative above the largest. As $p$ decreases strictly with $\theta$, the unique optimal difficulty lies between the extreme midpoints. At $p=1/2$ the derivative is $\sum_b(1-r_b)/(1+r_b)^2$. A positive sum favours a higher home success rate, a negative sum a lower one. Zero gives exactly $1/2$. \qed

\paragraph{Why not reward the signed margin?}
For $\beta_a<\beta_b$ the difference $\sigma(\beta_a-\theta)-\sigma(\beta_b-\theta)$ is negative at every finite difficulty and tends to zero at either extreme. For $\beta_a>\beta_b$ it is positive and peaks at $m_b$, since the logistic density is symmetric and decreases with distance from zero.

\paragraph{Why wins alone reward noise.}
Two solvers that succeed independently with probability one half give the home author expected credit $\tfrac12\cdot\tfrac12=\tfrac14$, even though the expected signed margin is zero. This also illustrates why counting decisive games alone cannot measure ranking precision.

\paragraph{Difficulty cancels in a game.}
Let $p_i=\sigma(\beta_i-\theta_t)$ and $p_j=\sigma(\beta_j-\theta_t)$ and assume independence given the task. Then
\[
  \Pr(i\text{ solved}\mid\text{exactly one solved})=\frac{p_i(1-p_j)}{p_i(1-p_j)+p_j(1-p_i)}
  =\frac{e^{\beta_i-\theta_t}}{e^{\beta_i-\theta_t}+e^{\beta_j-\theta_t}}=\frac{e^{\beta_i}}{e^{\beta_i}+e^{\beta_j}},
\]
using $p/(1-p)=e^{\beta-\theta_t}$. The right-hand side is the Bradley--Terry probability and does not contain $\theta_t$. The rating adds half a virtual win and half a virtual loss against an average entrant for each entrant, which keeps an unbeaten entrant finite.

\paragraph{Fitting and interpreting the scale.}
Write $s_i=\exp(\beta_i)$, let $w_i$ count wins and let $n_{ij}$ count games between $i$ and $j$. Starting from equal strengths for the point fit, we update all entries together and normalise by the geometric mean,
\[
  u_i=\frac{w_i+1/2}{1/(1+s_i)+\sum_{j\ne i} n_{ij}/(s_i+s_j)},\qquad
  s_i\leftarrow u_i\bigg/\left(\prod_k u_k\right)^{1/n},
\]
where the product runs over the $n$ entries in the fit.
We report $1500+400\log_{10}s_i$ plus a common shift for the pooled fit. Games on one task form a composite likelihood. Assuming independence would overstate the information in each answer.

\FloatBarrier
\section{Reasoning Operations}
\label{app:operations}
Following evidence-centred design \citep{mislevy2003}, we classify each family by what a correct answer establishes. LogiGLUE groups 24 datasets by deduction, induction and abduction \citep{luo2023logiglue}. We also distinguish construction from planning \citep{breuker1994}. In construction the referee checks an object's properties. In planning it checks the effects of actions or a policy \citep{valmeekam2023planbench}. A task may draw on several abilities \citep{fang2026taxonomy}, so the labels describe coverage and do not establish five independent skills.

\begin{table}[!htbp]
\caption{One setting, five tasks. Each ranked family has one primary operation. We did not test transfer to the applications.}
\label{tab:operations}
\centering\small
\begin{tabularx}{\linewidth}{@{}lr>{\raggedright\arraybackslash}p{.217\linewidth}>{\raggedright\arraybackslash}X>{\raggedright\arraybackslash}p{.203\linewidth}@{}}
\toprule
Operation & Families & What the solver supplies & A lamp with two switches & Illustrative application \\
\midrule
Construction & \OpsConstruction & An object meeting a specification & Design a circuit that implements a given truth table. & Writing code to a specification \\
Planning & \OpsPlanning & Actions or a policy to reach a goal & Turn on the lamp in as few moves as the rules allow. & Planning a migration in stages \\
Deduction & \OpsDeduction & A consequence of given facts and rules & Given the wiring and switch positions, will the lamp light? & Checking compliance with a contract \\
Induction & \OpsInduction & A rule or its prediction for a new case & Infer the wiring rule from examples and predict an unseen case. & Inferring a format from examples \\
Abduction & \OpsAbduction & An explanation for an observation & Given the wiring, which hidden switch positions could explain a lit lamp? & Diagnosing a software fault \\
\bottomrule
\end{tabularx}
\end{table}

\FloatBarrier
\section{Demonstration Families}
\label{app:demo}
We built five separate families to show how the protocol works. Each illustrates one reasoning operation and one way a plausible answer can fail. None contributes to the ladder. The supplement includes rules, graders, admitted tasks and replies. Readers can rerun admission and grading, including checks of alternative solutions.

\paragraph{Two kinds of referee.}
In parcels and jump cards the author supplies a witness. The referee can verify a solution without finding one from scratch. In night watch, round robin and hidden crates the referee must establish optimality or necessity. Its search budget can then limit which tasks reach the solvers. Both designs require admission checks. If a simple method suffices, even a large instance can reveal little about the differences between solvers.

\subsection{Construction with Parcels}
\label{app:parcels}
\begin{figure}[!htbp]
\centering
\includegraphics[width=0.59\linewidth]{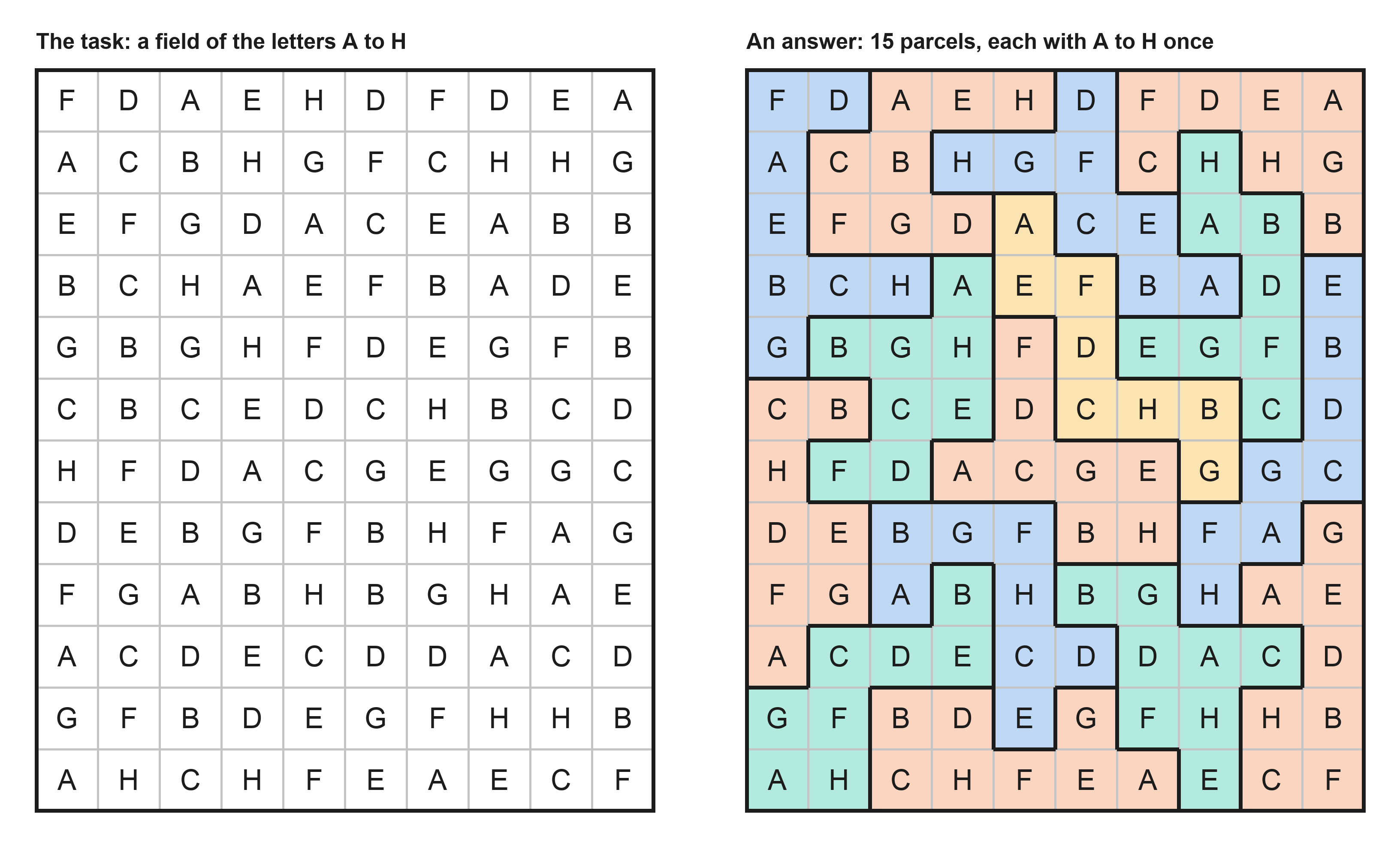}
\caption{A $12\times10$ grid with eight letters and the author's partition into 15 parcels. Two of the five leading solvers found a valid partition.}
\label{fig:parcels}
\end{figure}

A grid contains the first $k$ letters of the alphabet. Partition it into connected groups of $k$ cells so that each group contains every letter once (Figure~\ref{fig:parcels}). A locally valid region can leave its neighbours without a required letter. The challenge is to satisfy all regions at once.

The author submits a partition. The referee assigns letters within each region and keeps the hardest of up to eight assignments for its bounded search. It rejects simple cuts into bars or uniform blocks and requires at least 1,200 candidate regions, each connected and containing every letter once. Its search starts with the most constrained cell and must reach a dead end or exhaust its budget. When we reversed the order of candidate regions, the search solved one of the 96 scored grids (\texttt{parcels-081}) without backtracking (see the demonstration README).$^\dagger$ The five leaders each solved 68 to 89 grids.

\FloatBarrier
\subsection{Planning a Night Watch}
\begin{figure}[!htbp]
\centering
\includegraphics[width=0.75\linewidth]{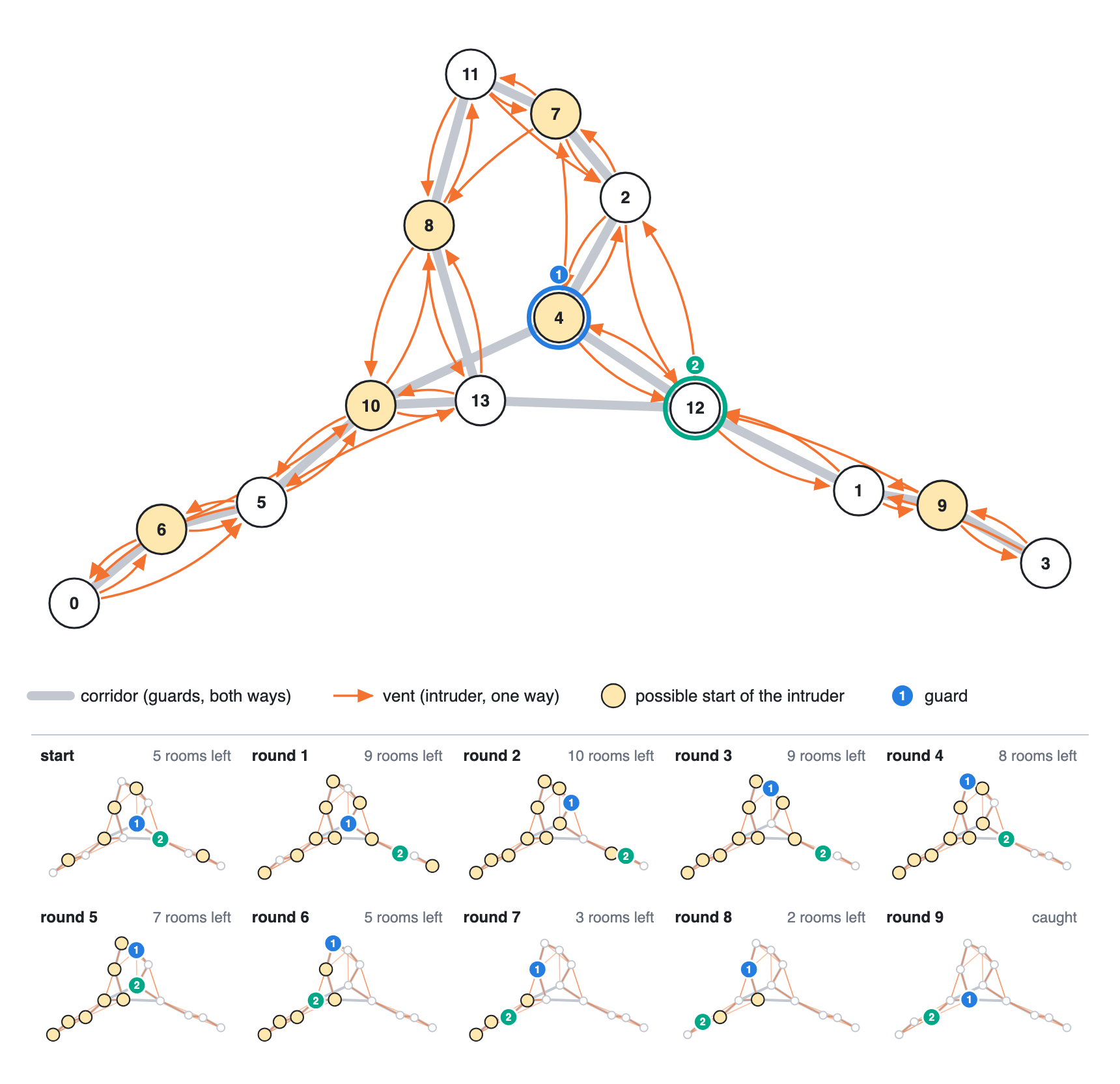}
\caption{Night watch with two guards in 14 rooms. Grey edges are corridors, orange arrows are vents and shading shows possible intruder locations. The plan below guarantees capture in nine rounds. All five leaders returned valid plans of ten or eleven rounds.}
\label{fig:nightwatch}
\end{figure}

Guards move along one corridor per round or wait. An unseen intruder starts in a marked room and must follow an outgoing one-way vent after the guards move. Sharing a room with a guard means capture. The solver must commit to a shortest sequence of guard positions that guarantees capture for every possible start and route (Figure~\ref{fig:nightwatch}).

A plan can be optimal even when the intruder's possible locations temporarily increase. We require at least five rounds, a choice of vents in at least half the rooms the intruder can occupy, and instances where neither a greedy rule nor a two-round lookahead guarantees a shortest plan. The referee searches over guard positions and possible intruder locations within fixed work and memory limits. Admitted buildings had 9 to 225 rooms. Of 28 failures by the five leaders, 23 guaranteed capture but took too many rounds.

\FloatBarrier
\subsection{Deduction in a Round Robin}
\begin{figure}[!htbp]
\centering
\includegraphics[width=0.78\linewidth]{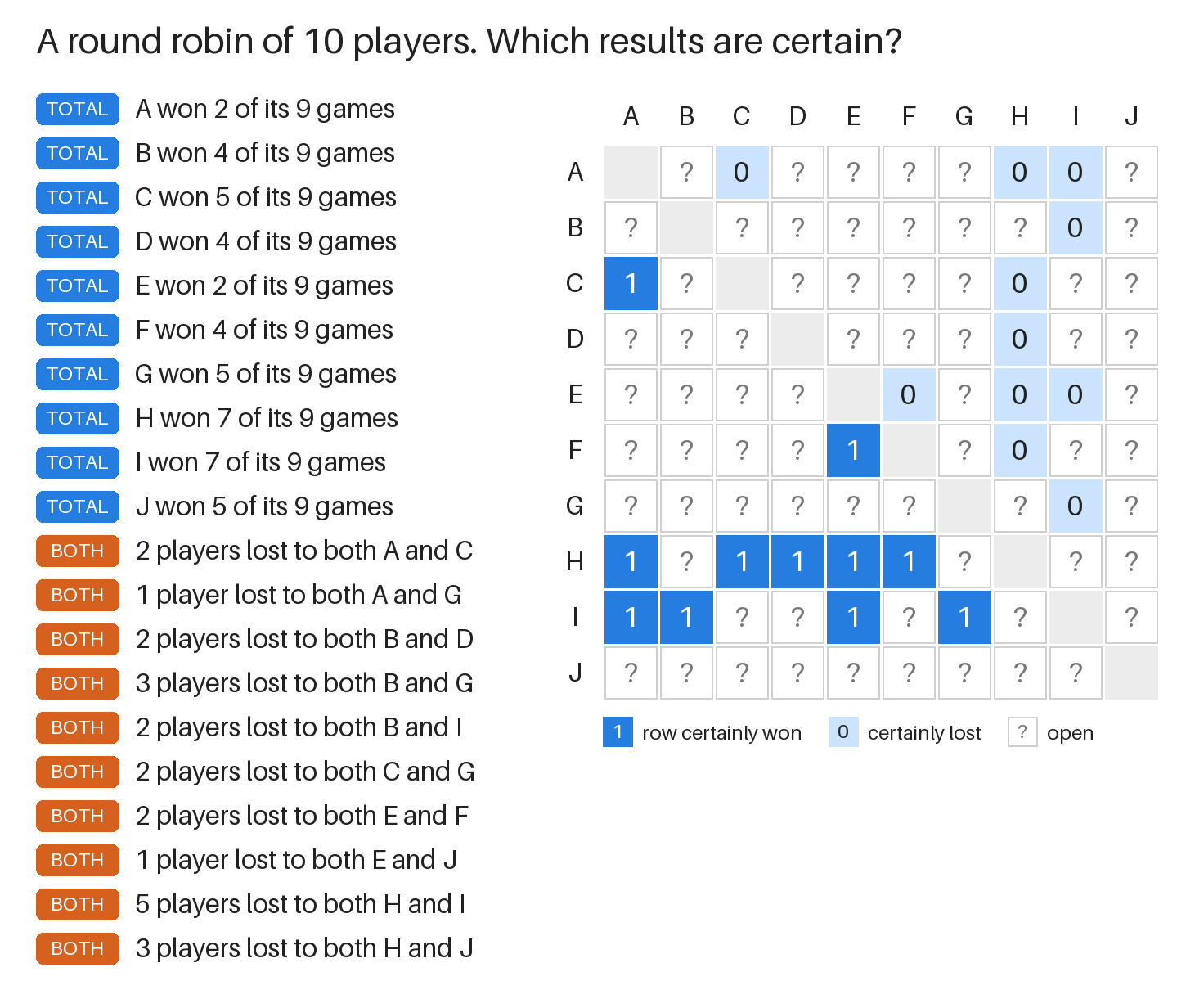}
\caption{Round robin. Solvers receive the facts as text. Eleven of 45 outcomes follow necessarily. Four of the five leaders \mbox{identified exactly these outcomes.}}
\label{fig:roundrobin}
\end{figure}

Every pair of players met once and one won. Given partial information, list exactly those wins that follow in every consistent tournament (Figure~\ref{fig:roundrobin}). The clues can specify a player's total, wins against a named group, the winner of one game, or how many opponents two players both beat. To show that a game remains open, it suffices to find two consistent completions with different winners. To establish a forced win, one must rule out every contrary completion.

The author provides a complete tournament and selects which facts to reveal. The referee computes their values. At least half the games must remain open. Checking player totals, examining each player's constraints alone and trying both directions of each open game must leave some forced results unresolved. The referee then searches for all implications under a work limit. That limit restricted what the strongest authors could submit.

\FloatBarrier
\subsection{Induction from Jump Cards}
\begin{figure}[!htbp]
\centering
\includegraphics[width=0.4\linewidth]{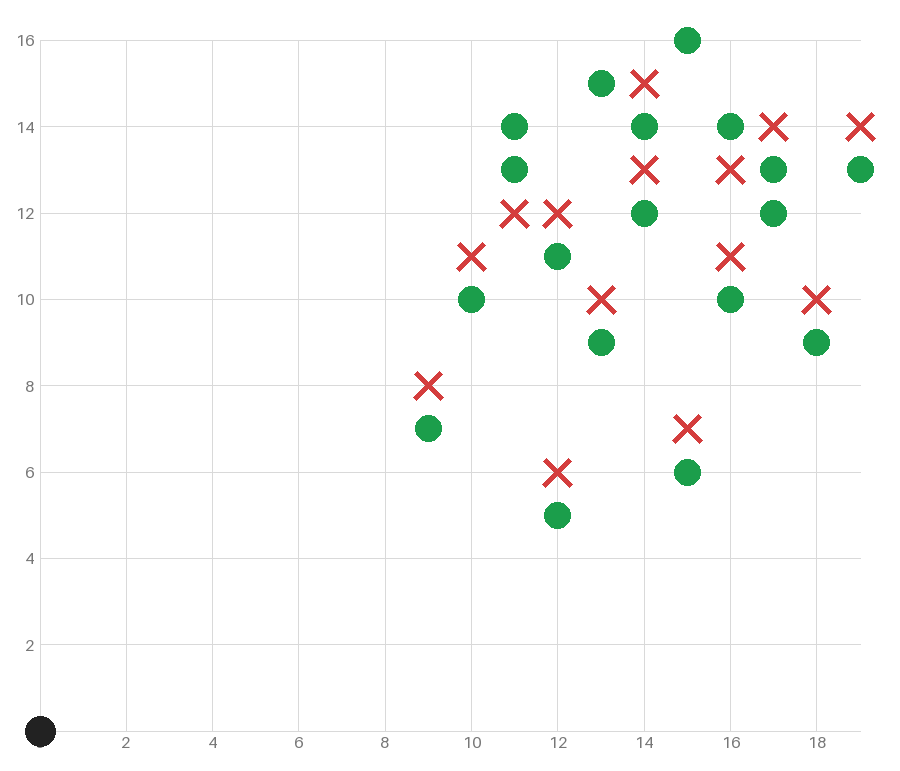}\hspace{0.04\linewidth}\includegraphics[width=0.4\linewidth]{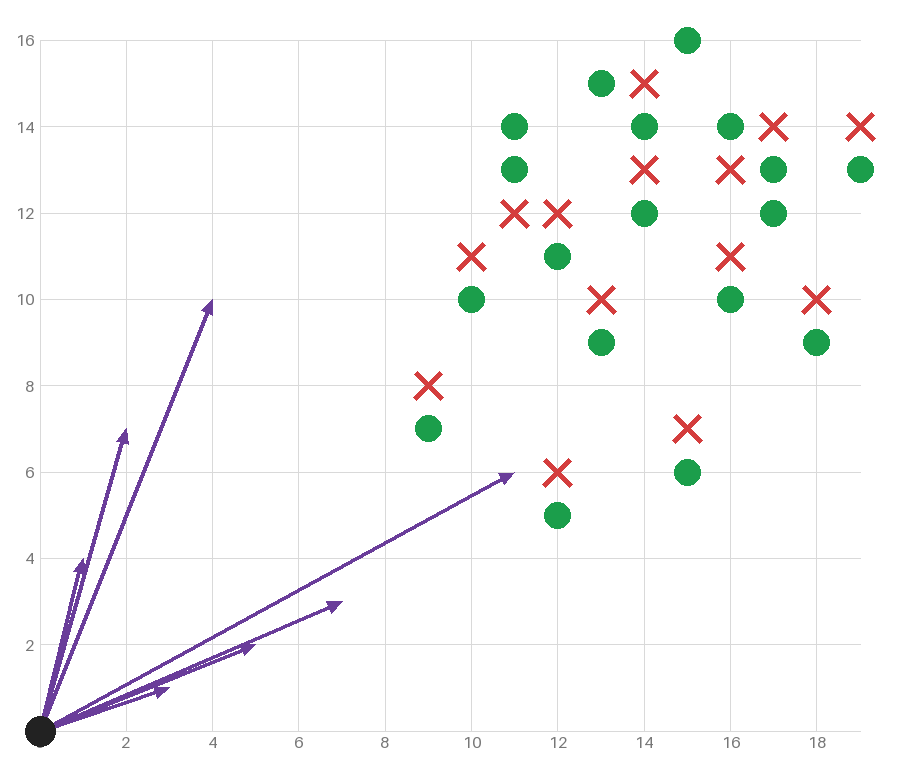}
\caption{Jump cards, a pilot task. Starting at the black disc, a hand must reach every green dot and avoid every red cross. The author's seven cards are shown at right. One of eight solvers found a valid hand.}
\label{fig:jumpcards}
\end{figure}

A piece starts at the origin. A card $[a,b]$ moves it $a$ squares right and $b$ squares up. Each card can be used once, so the reachable squares are the subset sums of a hand. Given the hand size $K$ and positive and negative examples, return at most $K$ cards consistent with all examples (Figure~\ref{fig:jumpcards}).

The author supplies a hidden hand. No positive example can be a card from that hand, the cards must vary in size, and treating the nearest examples as cards must fail. The referee enumerates the submitted hand's subset sums. More than half of correct hands differed from the author's. Two fifths of the five leaders' failures reached the output limit. A stronger gate could test whether a short search suffices before admitting a task.

\subsection{Abduction from Hidden Crates}
\begin{figure}[!htbp]
\centering
\includegraphics[width=0.38\linewidth]{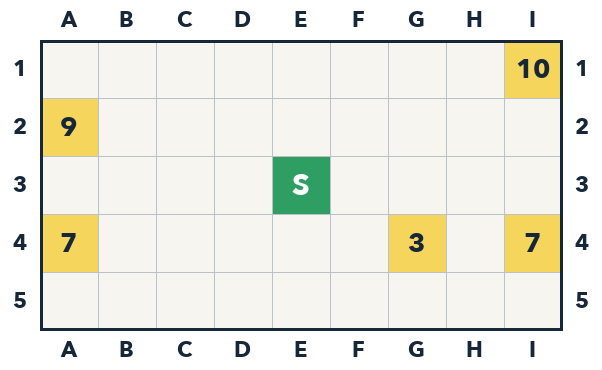}\hspace{0.04\linewidth}\includegraphics[width=0.38\linewidth]{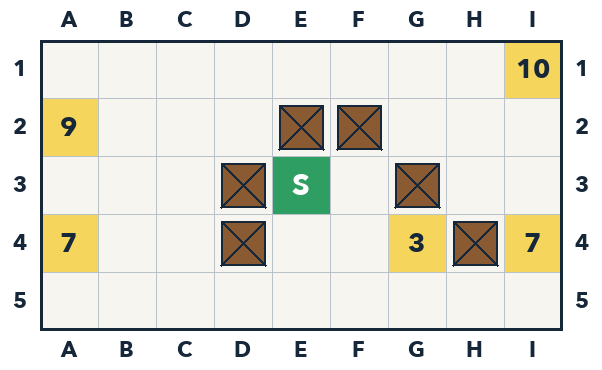}
\caption{Hidden crates, a pilot task. The left panel is the image sent to solvers. The right panel shows one minimum explanation with six blocked squares. Four of eight solvers failed.}
\label{fig:detours}
\end{figure}

A walker starts on the green square and can step to any unblocked orthogonal neighbour. Each yellow square gives the length of a shortest path to it. Infer a smallest set of blocked squares consistent with all distances (Figure~\ref{fig:detours}). Every failure among the five leaders in this run explained the observations but used one or two unnecessary crates.

Two one-pass methods must fail to find a smallest set. The gate also requires a larger feasible set from which no single crate can be removed. This creates a local minimum. Without that condition authors often wrote boards whose distances forced every crate location. The referee searches for minimum solutions, so its work budget limits the instances we can admit.

\FloatBarrier
\subsection{Design Failures and Evaluation}
We dropped a minimum rectangle cover task after the five leaders succeeded in 144 of 145 attempts on 29 instances within the referee's reach. In early versions of round robin and hidden crates, authors could reveal the answer through regular constructions. We added gates against these shortcuts.

\paragraph{Hosted panel.}
We tested enumeration, invariances and baselines. Eight models ran at high effort. GPT-6.2 Astra, GPT-6 Astra, GPT-6.1 Sol, GPT-6.2 Sol and Claude Fable 5.2 led Claude Opus 5, Claude Sonnet 5.5 and GPT-6 Luna in the series. We set three targets before each run. At least 75\% of slots should yield an admitted task, peers should solve less than 95\% of an author's scored tasks, and the five leaders should produce at least 0.5 games per task.

After a pilot with four scored slots per author, we tested selected editions with two warm-up and twelve scored slots (Table~\ref{tab:demo}). Jump cards reached its spending limit after 88 of 96 slots. We replayed the reported runs and inspected every failure of the five leaders.\looseness=-1

Table~\ref{tab:demo} counts three filter stops as peer failures. Omitting them in the replay leaves the rounded percentages unchanged.

\paragraph{Uncertainty.}
Resampling authors lowers the round robin admission interval's lower endpoint to 69\% because one author succeeded in only four of twelve slots. Hidden crates clears the target for games per task on the point estimate alone. Night watch also clears it at the lower task endpoint but falls to 0.35 at the lower author endpoint. Across ranked families in tournament three, tasks written by seven of these eight entries yielded a median of 0.64 games per task among the same five leaders (quartiles 0.36 and 1.00).

\paragraph{Open-weight panel.}
To extend coverage beyond two developers, five open-weight models attempted the same tasks (Table~\ref{tab:demoopen}). On average they solved 20\% to 50\% per family, often reaching the output limit on parcels and jump cards. As~authors, the five models each had two warm-up slots and four scored slots per family. Together they filled 29 of 30 slots for parcels, 19 for night watch, 21 for round robin, 30 for jump cards and 24 for hidden crates.

\begin{table}[!htbp]
\caption{Hosted panel. Admission uses decided scored slots. Other solvers exclude the author. Decisive counts games per task among the five leaders. Parentheses give 95\% task bootstrap intervals.}
\label{tab:demo}
\centering\small
\begin{tabular}{llrccc}
\toprule
Family & Operation & Tasks & Admitted \% & Others solve \% & Decisive \\
\midrule
Parcels & Construction & 96 & 100 & 67 (62 to 73) & 1.96 (1.48 to 2.48) \\
Night watch & Planning & 96 & 100 & 80 (76 to 84) & 0.83 (0.50 to 1.19) \\
Round robin & Deduction & 82 & 85 & 66 (60 to 71) & 1.85 (1.37 to 2.37) \\
Jump cards & Induction & 88 & 100 & 60 (53 to 67) & 1.64 (1.16 to 2.11) \\
Hidden crates & Abduction & 96 & 100 & 79 (75 to 83) & 0.75 (0.44 to 1.08) \\
\bottomrule
\end{tabular}
\end{table}

\begin{table}[!htbp]
\caption{Percentage of the scored tasks in Table~\ref{tab:demo} solved by each open-weight model at its tournament settings.}
\label{tab:demoopen}
\centering\small
\begin{tabular}{lccccc}
\toprule
Family & Kimi K3.1 Pro & Qwen3.8-Flash-Next & Inkling 2 Mini & MiMo-V2.6-Flash & Qwen4-35B-A3B \\
\midrule
Parcels & 52 & 16 & 10 & 15 & 20 \\
Night watch & 91 & 58 & 32 & 35 & 34 \\
Round robin & 70 & 39 & 21 & 15 & 18 \\
Jump cards & 36 & 20 & 11 & 15 & 16 \\
Hidden crates & 94 & 71 & 58 & 11 & 14 \\
\bottomrule
\end{tabular}
\end{table}

\FloatBarrier
\section{Entries}
\label{app:entries}
Table~\ref{tab:entries} lists the \SerEntrants{} entries from \SerDevelopers{} developers by developer and release date; T gives the tournaments each entry played. A model tested at two reasoning efforts has two entries. Names include the serving precision where it differs from the published default. \SerOpenWeights{} entries use open weights. The dates record releases, not request times. The recorded settings identify the evaluated configurations but cannot guarantee that a hosted service will return the same behaviour later.

\begin{table}[!htbp]
\caption{Model configurations. Dates are in 2026. Open indicates open weights. The digits in T identify each tournament played.}
\label{tab:entries}
\centering\footnotesize
\setlength{\tabcolsep}{3pt}
\resizebox{\textwidth}{!}{%
\begin{tabular}{llrcc@{\hskip 14pt}llrcc}
\toprule
Entry & Developer & Released & Open & T & Entry & Developer & Released & Open & T \\
\midrule
Qwen3.8-27B xhigh & Alibaba & 14 Aug & yes & 1 & Nemotron 3.5 Lightning thinking & NVIDIA & 11 Aug & yes & 1 \\
Qwen3.8-Flash-Next xhigh & Alibaba & 26 Aug & yes & 13 & Nemotron 3.5 Super thinking & NVIDIA & 15 Oct & yes & 2 \\
Qwen4-35B-A3B high & Alibaba & 3 Dec & yes & 3 & GPT-5.6 Sol high & OpenAI & 9 Jul & no & 1 \\
Amazon Ergo 1.0 MXFP4 & Amazon & 1 Dec & yes & 3 & GPT-6 Astra high & OpenAI & 3 Sep & no & 123 \\
Claude Sonnet 5 high & Anthropic & 30 Jun & no & 12 & GPT-6 Astra medium & OpenAI & 3 Sep & no & 123 \\
Claude Opus 5 high & Anthropic & 24 Jul & no & 123 & GPT-6 Luna high & OpenAI & 22 Sep & no & 1 \\
Claude Opus 5.5 high & Anthropic & 22 Sep & no & 12 & GPT-6.1 Sol high & OpenAI & 29 Sep & no & 123 \\
Claude Opus 5.5 medium & Anthropic & 22 Sep & no & 1 & GPT-6.1 Sol medium & OpenAI & 29 Sep & no & 12 \\
Claude Sonnet 5.5 high & Anthropic & 28 Sep & no & 13 & GPT-6.1 Terra high & OpenAI & 26 Oct & no & 2 \\
Claude Haiku 5.5 high & Anthropic & 7 Oct & no & 2 & GPT-6.2 Astra high & OpenAI & 17 Nov & no & 3 \\
Claude Fable 5.2 high & Anthropic & 9 Nov & no & 23 & GPT-6.2 Astra medium & OpenAI & 17 Nov & no & 3 \\
Claude Fable 5.2 medium & Anthropic & 9 Nov & no & 23 & GPT-6.2 Sol high & OpenAI & 17 Nov & no & 3 \\
DeepSeek V4.1 Flash 1017 high & DeepSeek & 17 Oct & yes & 2 & GPT-6.2 Sol medium & OpenAI & 17 Nov & no & 3 \\
Gemma 4 31B thinking & Google & 2 Apr & yes & 12 & Laguna S 2.1 thinking & Poolside & 21 Jul & yes & 1 \\
Gemini 4 Carbon high & Google & 10 Nov & no & 2 & Hy4 FP8 high & Tencent & 20 Nov & yes & 3 \\
Gemini 4 Hydrogen high & Google & 12 Nov & no & 2 & Inkling 2 Mini high & Thinking Machines Lab & 20 Nov & yes & 3 \\
Gemini 4 Neon high & Google & 18 Nov & no & 3 & Grok 4.6 high & xAI & 12 Aug & no & 1 \\
Muse Glimmer 30B high & Meta & 10 Aug & yes & 1 & Grok 4.7 high & xAI & 21 Sep & no & 12 \\
Muse Spark Open NVFP4 xhigh & Meta & 15 Oct & yes & 2 & MiMo-V2.6-Flash thinking & Xiaomi & 21 Sep & yes & 13 \\
Mistral Small 4 high & Mistral AI & 16 Mar & yes & 1 & MiMo-V2.6-Pro thinking & Xiaomi & 21 Sep & yes & 1 \\
Kimi K3 max & Moonshot AI & 16 Jul & yes & 12 & GLM-5.3-Flash max & Z.ai & 26 Aug & yes & 1 \\
Kimi K3.1 Pro max & Moonshot AI & 23 Oct & yes & 23 & GLM-5.3 max & Z.ai & 28 Aug & yes & 1 \\
 
\bottomrule
\end{tabular}}
\end{table}

\FloatBarrier
\section{The Ladder in Numbers}
\label{app:results}
Only admitted scored tasks enter the ratings (Table~\ref{tab:series}). Table~\ref{tab:ladder} gives the pooled ratings and their 95\% intervals from resampling tasks or families. To see how much the ratings depend on who supplied the tasks, we also resample authors and developers (Table~\ref{tab:units}).$^\dagger$

As in Section~\ref{sec:ladder}, the \SerAnchorEntries{} entries of the first tournament average 1500 in the pooled fit, and also within every resample. The mean over all \SerEntrants{} is then \SerAllMean{}. The largest change for an original entry between its first and final rating is \SerAnchorMove{} points. Each standalone fit in Tables~\ref{tab:tone}--\ref{tab:tthree} instead centres its own roster at 1500. Comparing these absolute numbers across tournaments would confound a change in performance with a change in opponents.

The standalone tables show 95\% intervals from \SerDraws{} task resamples. The \emph{Filter} column counts filter stops as failures. The \emph{Missing} column counts absent replies as failures while omitting filter stops. Solved is the percentage correct among graded attempts. Admitted counts the entry's own admitted scored tasks. The last five columns of Table~\ref{tab:tthree} give ratings fitted separately for each operation. Gemini 4 Neon high leads GPT-6.2 Astra high by 145 points in construction but trails by 312 in abduction. These descriptive contrasts use few families per operation.

\begin{table}[!htbp]
\caption{Tournament sizes. A decisive game pairs two graded attempts on the same task with different outcomes.}
\label{tab:series}
\centering\small
\begin{tabular}{lrrr}
\toprule
 & First & Second & Third \\
\midrule
Entries & \TOneEntrants & \TTwoEntrants & \TThreeEntrants \\
Sequences & \TOneSequences & \TTwoSequences & \TThreeSequences \\
Scored slots & \TOneSlots & \TTwoSlots & \TThreeSlots \\
Scored tasks admitted & \TOneTasks & \TTwoTasks & \TThreeTasks \\
Warm-up tasks admitted & \TOneOpening & \TTwoOpening & \TThreeOpening \\
Graded attempts & \TOneSolves & \TTwoSolves & \TThreeSolves \\
Decisive games & 195{,}260 & 91{,}746 & 87{,}006 \\
Pairs tested & \TOnePairs & \TTwoPairs & \TThreePairs \\
\bottomrule
\end{tabular}
\end{table}

\begin{table}[!htbp]
\caption{The pooled ladder under the default policy. T identifies tournaments. Each 95\% interval comes from \SerDraws{} resamples of tasks or whole families, with the original cohort centred at 1500 in every fit.}
\label{tab:ladder}
\centering\footnotesize
\setlength{\tabcolsep}{3pt}
\resizebox{\textwidth}{!}{%
\begin{tabular}{rlcrcc@{\hskip 14pt}rlcrcc}
\toprule
\# & Entry & T & Rating & Tasks & Families & \# & Entry & T & Rating & Tasks & Families \\
\midrule
1 & GPT-6.2 Astra high & 3 & 2318 & 2255--2402 & 2251--2419 & 23 & Kimi K3 max & 12 & 1610 & 1594--1627 & 1573--1649 \\
2 & Gemini 4 Neon high & 3 & 2317 & 2258--2393 & 2238--2426 & 24 & Grok 4.6 high & 1 & 1586 & 1565--1608 & 1518--1659 \\
3 & GPT-6 Astra high & 123 & 2300 & 2264--2343 & 2242--2371 & 25 & Claude Haiku 5.5 high & 2 & 1572 & 1546--1598 & 1523--1623 \\
4 & Gemini 4 Carbon high & 2 & 2254 & 2200--2319 & 2192--2349 & 26 & Grok 4.7 high & 12 & 1566 & 1550--1582 & 1511--1620 \\
5 & GPT-6.1 Sol high & 123 & 2190 & 2160--2223 & 2147--2238 & 27 & Amazon Ergo 1.0 MXFP4 & 3 & 1513 & 1487--1539 & 1465--1565 \\
6 & Claude Fable 5.2 high & 23 & 2138 & 2104--2177 & 2077--2203 & 28 & Qwen3.8-Flash-Next xhigh & 13 & 1474 & 1457--1490 & 1434--1513 \\
7 & GPT-6.2 Sol high & 3 & 2100 & 2056--2147 & 2036--2179 & 29 & Muse Spark Open NVFP4 xhigh & 2 & 1459 & 1434--1482 & 1416--1505 \\
8 & GPT-6 Astra medium & 123 & 2017 & 1995--2040 & 1969--2074 & 30 & MiMo-V2.6-Pro thinking & 1 & 1435 & 1413--1457 & 1376--1490 \\
9 & GPT-6.2 Astra medium & 3 & 2008 & 1974--2046 & 1954--2076 & 31 & GLM-5.3 max & 1 & 1426 & 1403--1450 & 1368--1482 \\
10 & Gemini 4 Hydrogen high & 2 & 1935 & 1904--1968 & 1883--2001 & 32 & Qwen3.8-27B xhigh & 1 & 1400 & 1378--1422 & 1360--1437 \\
11 & Claude Fable 5.2 medium & 23 & 1920 & 1894--1947 & 1845--2001 & 33 & Claude Sonnet 5 high & 12 & 1373 & 1356--1389 & 1316--1430 \\
12 & GPT-6.1 Sol medium & 12 & 1872 & 1850--1895 & 1826--1926 & 34 & Inkling 2 Mini high & 3 & 1331 & 1304--1357 & 1277--1382 \\
13 & GPT-6.2 Sol medium & 3 & 1860 & 1830--1892 & 1788--1940 & 35 & Nemotron 3.5 Super thinking & 2 & 1325 & 1298--1351 & 1279--1365 \\
14 & Claude Opus 5.5 high & 12 & 1813 & 1790--1839 & 1749--1886 & 36 & MiMo-V2.6-Flash thinking & 13 & 1322 & 1305--1339 & 1276--1365 \\
15 & GPT-6.1 Terra high & 2 & 1803 & 1775--1833 & 1749--1863 & 37 & Qwen4-35B-A3B high & 3 & 1318 & 1291--1345 & 1269--1364 \\
16 & Claude Opus 5 high & 123 & 1803 & 1786--1821 & 1757--1855 & 38 & GLM-5.3-Flash max & 1 & 1309 & 1286--1331 & 1241--1373 \\
17 & Kimi K3.1 Pro max & 23 & 1797 & 1777--1818 & 1754--1851 & 39 & GPT-6 Luna high & 1 & 1306 & 1285--1327 & 1254--1362 \\
18 & GPT-5.6 Sol high & 1 & 1795 & 1767--1825 & 1750--1842 & 40 & Muse Glimmer 30B high & 1 & 1298 & 1278--1318 & 1258--1339 \\
19 & Hy4 FP8 high & 3 & 1716 & 1691--1741 & 1676--1763 & 41 & Gemma 4 31B thinking & 12 & 997 & 977--1015 & 929--1050 \\
20 & Claude Opus 5.5 medium & 1 & 1696 & 1667--1725 & 1618--1777 & 42 & Nemotron 3.5 Lightning thinking & 1 & 843 & 811--871 & 748--910 \\
21 & DeepSeek V4.1 Flash 1017 high & 2 & 1674 & 1650--1700 & 1616--1734 & 43 & Mistral Small 4 high & 1 & 769 & 733--801 & 689--823 \\
22 & Claude Sonnet 5.5 high & 13 & 1640 & 1620--1661 & 1559--1726 & 44 & Laguna S 2.1 thinking & 1 & 659 & 616--697 & 537--738 \\
 
\bottomrule
\end{tabular}}
\end{table}

\begin{table}[!htbp]
\caption{Sensitivity to the resampling unit (\SerDrawsUnits{} draws each). Half-width is the median across entries in rating points. Ordered counts the pairs among the top twelve whose 95\% difference interval excludes zero. A resample that leaves an entry without a task is drawn again; this happened in \SerUnitsRedrawn{} of the resamples of developers.}
\label{tab:units}
\centering\small
\begin{tabular}{lrrr}
\toprule
Resampled unit & Units & Half-width & Ordered \\
\midrule
Tasks & 5{,}235 & 25 & 57 of 66 \\
Families & 25 & 57 & 50 of 66 \\
Authors of the tasks & 44 & 35 & 57 of 66 \\
Developers of the authors & 16 & 47 & 52 of 66 \\
 
\bottomrule
\end{tabular}
\end{table}

\begin{table}[!htbp]
\caption{First tournament, with the mean rating set to 1500 over its own entries.}
\label{tab:tone}
\centering\small
\begin{tabular}{rlrcrrr}
\toprule
\# & Entry & Rating & 95\% interval & Filter & Solved \% & Admitted \\
\midrule
1 & GPT-6 Astra high & 2309 & 2238--2404 & 2311 & 97.9 & 97 \\
2 & GPT-6.1 Sol high & 2177 & 2120--2248 & 2180 & 96.6 & 95 \\
3 & GPT-6 Astra medium & 1995 & 1953--2042 & 1997 & 93.7 & 94 \\
4 & GPT-6.1 Sol medium & 1862 & 1830--1896 & 1863 & 89.1 & 93 \\
5 & Claude Opus 5.5 high & 1799 & 1766--1835 & 1791 & 89.5 & 82 \\
6 & Claude Opus 5 high & 1799 & 1768--1830 & 1798 & 86.3 & 91 \\
7 & GPT-5.6 Sol high & 1793 & 1765--1822 & 1794 & 85.2 & 94 \\
8 & Claude Opus 5.5 medium & 1696 & 1667--1726 & 1693 & 84.6 & 84 \\
9 & Kimi K3 max & 1624 & 1601--1646 & 1624 & 74.8 & 87 \\
10 & Claude Sonnet 5.5 high & 1618 & 1592--1645 & 1618 & 78.4 & 96 \\
11 & Grok 4.6 high & 1586 & 1563--1607 & 1585 & 71.9 & 86 \\
12 & Grok 4.7 high & 1571 & 1550--1592 & 1571 & 70.8 & 86 \\
13 & Qwen3.8-Flash-Next xhigh & 1487 & 1464--1508 & 1487 & 65.5 & 90 \\
14 & MiMo-V2.6-Pro thinking & 1436 & 1413--1458 & 1436 & 61.7 & 64 \\
15 & GLM-5.3 max & 1427 & 1403--1450 & 1428 & 62.2 & 50 \\
16 & Qwen3.8-27B xhigh & 1401 & 1378--1423 & 1401 & 58.8 & 86 \\
17 & Claude Sonnet 5 high & 1383 & 1361--1405 & 1383 & 57.6 & 73 \\
18 & MiMo-V2.6-Flash thinking & 1320 & 1298--1342 & 1320 & 52.5 & 61 \\
19 & GLM-5.3-Flash max & 1311 & 1287--1333 & 1311 & 51.6 & 64 \\
20 & GPT-6 Luna high & 1308 & 1286--1329 & 1308 & 50.9 & 89 \\
21 & Muse Glimmer 30B high & 1300 & 1279--1319 & 1300 & 50.7 & 61 \\
22 & Gemma 4 31B thinking & 1016 & 991--1038 & 1016 & 27.5 & 39 \\
23 & Nemotron 3.5 Lightning thinking & 847 & 815--875 & 847 & 17.8 & 23 \\
24 & Mistral Small 4 high & 773 & 737--806 & 773 & 13.7 & 24 \\
25 & Laguna S 2.1 thinking & 664 & 619--702 & 664 & 10.2 & 15 \\
 
\bottomrule
\end{tabular}
\end{table}

\begin{table}[!htbp]
\caption{Second tournament, with the mean rating set to 1500 over its own entries.}
\label{tab:ttwo}
\centering\small
\begin{tabular}{rlrcrrr}
\toprule
\# & Entry & Rating & 95\% interval & Filter & Solved \% & Admitted \\
\midrule
1 & GPT-6 Astra high & 2055 & 1996--2132 & 2057 & 97.0 & 95 \\
2 & Gemini 4 Carbon high & 1991 & 1940--2051 & 1986 & 95.9 & 85 \\
3 & GPT-6.1 Sol high & 1928 & 1880--1984 & 1930 & 95.5 & 98 \\
4 & Claude Fable 5.2 high & 1922 & 1871--1983 & 1924 & 95.8 & 97 \\
5 & GPT-6 Astra medium & 1773 & 1735--1814 & 1775 & 92.2 & 93 \\
6 & Gemini 4 Hydrogen high & 1667 & 1637--1697 & 1667 & 87.8 & 93 \\
7 & Claude Fable 5.2 medium & 1630 & 1597--1666 & 1633 & 88.2 & 97 \\
8 & GPT-6.1 Sol medium & 1609 & 1580--1638 & 1611 & 86.0 & 97 \\
9 & Claude Opus 5.5 high & 1556 & 1525--1587 & 1547 & 85.9 & 80 \\
10 & Kimi K3.1 Pro max & 1539 & 1512--1566 & 1540 & 81.8 & 96 \\
11 & Claude Opus 5 high & 1539 & 1512--1567 & 1536 & 82.0 & 97 \\
12 & GPT-6.1 Terra high & 1533 & 1505--1560 & 1534 & 81.7 & 96 \\
13 & DeepSeek V4.1 Flash 1017 high & 1402 & 1378--1425 & 1403 & 71.9 & 90 \\
14 & Kimi K3 max & 1318 & 1294--1340 & 1318 & 66.6 & 92 \\
15 & Claude Haiku 5.5 high & 1298 & 1272--1320 & 1298 & 65.3 & 68 \\
16 & Grok 4.7 high & 1281 & 1257--1304 & 1281 & 64.9 & 77 \\
17 & Muse Spark Open NVFP4 xhigh & 1182 & 1158--1204 & 1182 & 56.9 & 83 \\
18 & Claude Sonnet 5 high & 1075 & 1048--1099 & 1075 & 48.7 & 65 \\
19 & Nemotron 3.5 Super thinking & 1044 & 1016--1070 & 1044 & 46.2 & 62 \\
20 & Gemma 4 31B thinking & 658 & 618--693 & 658 & 20.3 & 36 \\
 
\bottomrule
\end{tabular}
\end{table}

\clearpage
\begin{table}[!htbp]
\caption{Third tournament, with the mean rating set to 1500 over its own entries. ``Missing'' counts absent replies as failures and omits~filter~stops~(Section~\ref{sec:views}).}
\label{tab:tthree}
\centering
\begingroup
\ExplSyntaxOn
\ior_new:N \l_tthree_file_ior
\prop_new:N \l_tthree_ops_prop
\tl_new:N \l_tthree_rows_tl
\cs_new_protected:Npn \tthree_operations:w #1 & #2 \\ {
  \exp_args:NNe \prop_put:Nnn \l_tthree_ops_prop {\tl_trim_spaces:n {#1}} {#2}
}
\cs_new_protected:Npn \tthree_result:w #1 & #2 & #3 \\ {
  \exp_args:NNe \prop_pop:NnNTF \l_tthree_ops_prop {\tl_trim_spaces:n {#2}} \l_tmpa_tl {
    \tl_put_right:Nn \l_tthree_rows_tl {#1 & #2 & #3 &}
    \tl_put_right:NV \l_tthree_rows_tl \l_tmpa_tl
    \tl_put_right:Nn \l_tthree_rows_tl {\\}
  } { \PackageError{Turandot}{Missing~operation~ratings~for~#2}{} }
}
\cs_new_protected:Npn \readthirdtournament {
  \ior_open:Nn \l_tthree_file_ior {paper/gen/s2_ops_rows.tex}
  \ior_map_inline:Nn \l_tthree_file_ior { \tthree_operations:w ##1 }
  \ior_close:N \l_tthree_file_ior
  \ior_open:Nn \l_tthree_file_ior {paper/gen/s2_t3_rows.tex}
  \ior_map_inline:Nn \l_tthree_file_ior { \tthree_result:w ##1 }
  \ior_close:N \l_tthree_file_ior
  \prop_if_empty:NF \l_tthree_ops_prop {
    \PackageError{Turandot}{Unmatched~operation~ratings}{}
  }
}
\cs_new:Npn \thirdtournamentrows { \tl_use:N \l_tthree_rows_tl }
\ExplSyntaxOff
\readthirdtournament
\footnotesize
\setlength{\tabcolsep}{2.8pt}
\resizebox{\linewidth}{!}{%
\begin{tabular}{@{}rlrcrrrrrrrrr@{}}
\toprule
& & \multicolumn{6}{c}{Tournament results} & \multicolumn{5}{c}{Ratings by operation (each centred at 1500)}\\
\cmidrule(lr){3-8}\cmidrule(lr){9-13}
\# & Entry & Rating & 95\% interval & Filter & Missing & Solved \% & Admitted & Construction & Planning & Deduction & Induction & Abduction \\
\midrule
\thirdtournamentrows
\bottomrule
\end{tabular}}
\endgroup

\end{table}

\section{Tests of Expected Differences}
\label{app:pairs}
Table~\ref{tab:pairsall} names the expected winner first in each of the \PairsTotal{} planned comparisons (Section~\ref{sec:pairs}). We count tasks solved by each entry alone, requiring grades for both and excluding tasks written by either model at any effort.

\begin{table}[!htbp]
\caption{Expected differences by tournament (T). We report exact two-sided sign tests with Holm adjustment within each tournament.}
\label{tab:pairsall}
\centering\small
\begin{tabular}{clrrrr}
\toprule
T & Pair & First & Second & $p$ & Holm \\
\midrule
1 & Release: Opus 5.5 vs Opus 5 & 120 & 99 & 0.176 & 0.343 \\
1 & Release: Sonnet 5.5 vs Sonnet 5 & 445 & 103 & $<$0.001 & $<$0.001 \\
1 & Release: Grok 4.7 vs Grok 4.6 & 107 & 129 & 0.171 & 0.343 \\
1 & Tier: Opus 5.5 vs Sonnet 5.5 & 223 & 79 & $<$0.001 & $<$0.001 \\
1 & Tier: Opus 5 vs Sonnet 5 & 528 & 50 & $<$0.001 & $<$0.001 \\
1 & Size: Qwen3.8-Flash-Next vs Qwen3.8-27B & 264 & 144 & $<$0.001 & $<$0.001 \\
1 & Release: GPT-6.1 Sol vs GPT-5.6 Sol & 174 & 14 & $<$0.001 & $<$0.001 \\
1 & Tier: GPT-6 Astra vs GPT-6 Luna & 679 & 1 & $<$0.001 & $<$0.001 \\
1 & Effort: GPT-6 Astra high vs medium & 78 & 14 & $<$0.001 & $<$0.001 \\
1 & Effort: GPT-6.1 Sol high vs medium & 137 & 16 & $<$0.001 & $<$0.001 \\
1 & Effort: Opus 5.5 high vs medium & 150 & 69 & $<$0.001 & $<$0.001 \\
2 & Release: Kimi K3.1 Pro vs Kimi K3 & 309 & 57 & $<$0.001 & $<$0.001 \\
2 & Release: Opus 5.5 vs Opus 5 & 158 & 135 & 0.199 & 0.199 \\
2 & Tier: Fable 5.2 vs Opus 5.5 & 166 & 24 & $<$0.001 & $<$0.001 \\
2 & Tier: Fable 5.2 vs Haiku 5.5 & 445 & 18 & $<$0.001 & $<$0.001 \\
2 & Tier: GPT-6.1 Sol vs GPT-6.1 Terra & 212 & 16 & $<$0.001 & $<$0.001 \\
2 & Tier: Gemini 4 Carbon vs Hydrogen & 120 & 13 & $<$0.001 & $<$0.001 \\
2 & Tier: Opus 5 vs Sonnet 5 & 553 & 38 & $<$0.001 & $<$0.001 \\
2 & Effort: Fable 5.2 high vs medium & 132 & 27 & $<$0.001 & $<$0.001 \\
2 & Effort: GPT-6 Astra high vs medium & 84 & 15 & $<$0.001 & $<$0.001 \\
2 & Effort: GPT-6.1 Sol high vs medium & 155 & 20 & $<$0.001 & $<$0.001 \\
3 & Release: GPT-6.2 Astra vs GPT-6 Astra & 27 & 16 & 0.126 & 0.222 \\
3 & Release: GPT-6.2 Sol vs GPT-6.1 Sol & 42 & 59 & 0.111 & 0.222 \\
3 & Tier: GPT-6.2 Astra vs GPT-6.2 Sol & 61 & 15 & $<$0.001 & $<$0.001 \\
3 & Tier: Fable 5.2 vs Opus 5 & 231 & 32 & $<$0.001 & $<$0.001 \\
3 & Effort: GPT-6.2 Astra high vs medium & 115 & 14 & $<$0.001 & $<$0.001 \\
3 & Effort: GPT-6.2 Sol high vs medium & 168 & 41 & $<$0.001 & $<$0.001 \\
3 & Effort: GPT-6 Astra high vs medium & 108 & 19 & $<$0.001 & $<$0.001 \\
3 & Effort: Fable 5.2 high vs medium & 116 & 46 & $<$0.001 & $<$0.001 \\
 
\bottomrule
\end{tabular}
\end{table}

\FloatBarrier
\section{Planned Tests and Outcomes}
\label{app:marks}
Table~\ref{tab:marks} compares results with targets set before we examined each tournament's outcomes. The hard/easy slope comparison was planned but computed after the other analyses. We stratified tasks with at least one game by their observed solve fraction and broke ties with a seeded draw. We then regressed harder-half ratings on easier-half ratings and compared the result with 10,000 datasets simulated under the fitted model.

The number of decisive comparisons per task among the top five depends on the panel. Table~\ref{tab:marks} uses the five highest-rated models with one entry each. In tournament three these are also the five highest-rated entries, the panel of Section~\ref{sec:level} and Table~\ref{tab:families}. Appendix~\ref{app:generated} uses a third panel. The five leading models spanned about 520 points in tournament one and 220 in tournament three. A fall in that count need not mean the tasks became easier. The two leaders of tournament one solved \TOneLeaderSolved\%, \TTwoLeaderSolved\%, \TThreeLeaderSolved\% and 97\%, 95\%, 96\%, respectively, in successive tournaments.

For the agreement across operations we take the Pearson correlation of the ratings of each pair of operations across entries and divide by the geometric mean of the two operations' reliabilities. A reliability is the median Pearson correlation between fits on random halves of the operation's tasks, extended to full length by the Spearman--Brown formula. The means over the ten pairs are \TOneOpsAgreement{}, \TTwoOpsAgreement{} and \TThreeOpsAgreement{}, against 0.94, 0.96 and 0.96 without the correction.

\begin{table}[!htbp]
\caption{Prespecified targets. Bold entries miss a threshold. Calibration uses games among one entry per model, in bins of width 0.05 of the favourite's predicted win probability with at least 200 games. The near-copy count is descriptive. The control was inconclusive.}
\label{tab:marks}
\centering\small
\begin{tabular}{llccc}
\toprule
Reading & Mark & First & Second & Third \\
\midrule
Pairs favouring the expected entry & 9/11, 9/10, 7/8 & \TOnePairsExpected & \TTwoPairsExpected & \TThreePairsExpected \\
Significant reversals & none & 0 & 0 & 0 \\
Split-half rank correlation by task & at least 0.90 & \TOneHalvesTask & \TTwoHalvesTask & \TThreeHalvesTask \\
Split-half rank correlation by family & at least 0.85 & \TOneHalvesFamily & \TTwoHalvesFamily & \TThreeHalvesFamily \\
Held-out calibration slope & 0.85 to 1.15 & \TOneSlope & \TTwoSlope & \TThreeSlope \\
Largest held-out calibration gap & at most 0.05 & \TOneOffset & \textbf{\TTwoOffset} & \textbf{\TThreeOffset} \\
Agreement across operations & at least 0.95 & \TOneOpsAgreement & \TTwoOpsAgreement & \TThreeOpsAgreement \\
Harder on easier rating slope & within simulated 95\% & \TOneCancelSlope & \textbf{\TTwoCancelSlope} & \TThreeCancelSlope \\
Games per task among five leaders & at least 0.5 & \TOneHeadToHead & \TTwoHeadToHead & \TThreeHeadToHead \\
Authors above 10\% near copies & report count & 8 of 25 & 7 of 20 & 7 of 19 \\
\midrule
Newcomer placements covering later rating & 6 of 8 & \multicolumn{3}{c}{\textbf{\PlaceInside{} of \PlaceTotal}} \\
Returning placements covering later rating & 8 of 10 & \multicolumn{3}{c}{\RetroTwoInside{} of \RetroTwoTotal} \\
Change in peer accuracy with warm-up tasks & at most $-5$ pp, interval excludes 0 & \multicolumn{3}{c}{\CtlDiff{} pp (\CtlLow{} to \CtlHigh)} \\
\bottomrule
\end{tabular}
\end{table}

\FloatBarrier
\section{Ratings Across Tournaments}
\label{app:across}
\paragraph{Placement.}
We placed eight open-weight newcomers on the first tournament's ladder using 400 tasks, averaging 16 per family. One text-only entry received 364 eligible tasks. For 95\% placement intervals we resampled the first tournament's tasks and refitted the ladder in each draw. These intervals omit uncertainty in the later ratings, which pool results through each entry's debut tournament (Table~\ref{tab:placement}). After the initial comparison we chose to centre the later ratings on the first cohort.

We also placed the ten returning entries in tournament two retrospectively using their earlier responses on the same sample and a ladder fitted without them. The placement intervals covered \RetroTwoInside{} of \RetroTwoTotal{} ratings earned from second-tournament games alone on the pooled ladder, shifted to the scale of tournament one. The mean absolute gap was \RetroTwoAbsGap{} points.

\begin{table}[!htbp]
\caption{Provisional placements versus subsequent ratings. T is the debut tournament. Gap is earned minus placed. In indicates whether the interval contains the later point estimate.}
\label{tab:placement}
\centering\small
\begin{tabular}{clrrcrrc}
\toprule
T & Entry & Solved & Placed & 95\% interval & Earned & Gap & In \\
\midrule
2 & Kimi K3.1 Pro max & 345/400 & 1803 & 1744--1874 & 1813 & $+$10 & yes \\
2 & DeepSeek V4.1 Flash 1017 high & 301/400 & 1617 & 1567--1669 & 1678 & $+$61 & no \\
2 & Muse Spark Open NVFP4 xhigh & 272/400 & 1514 & 1467--1562 & 1462 & $-$52 & no \\
2 & Nemotron 3.5 Super thinking & 221/400 & 1329 & 1281--1374 & 1328 & $-$1 & yes \\
3 & Hy4 FP8 high & 325/400 & 1713 & 1658--1773 & 1716 & $+$3 & yes \\
3 & Amazon Ergo 1.0 MXFP4 & 248/364 & 1475 & 1423--1530 & 1513 & $+$38 & yes \\
3 & Inkling 2 Mini high & 242/400 & 1397 & 1352--1443 & 1331 & $-$66 & no \\
3 & Qwen4-35B-A3B high & 225/400 & 1342 & 1297--1388 & 1318 & $-$24 & yes \\
 
\bottomrule
\end{tabular}
\end{table}

\paragraph{Repeated comparisons.}$^\dagger$
Let $a$ and $b$ count tasks solved by each entry alone in one tournament. We estimate the odds by $(a+1/2)/(b+1/2)$ and compare log odds across tournaments. The approximate standard error of the change is the square root of the sum of $1/(\mathrm{count}+1/2)$ over the four counts. Pairs share entries and tasks, so we interpret the changes in Table~\ref{tab:across} descriptively.\looseness=-1

In \OddsBeyond{} of \OddsPairs{} comparisons the shift exceeded 1.96 standard errors. Claude Fable 5.2 high and medium split their decisive games \FlagEarlier{} in tournament two and \FlagLater{} in tournament three. Either the models or the tasks could have changed.

\begin{table}[!htbp]
\caption{Changes in log odds for returning pairs. Beyond counts shifts exceeding 1.96 standard errors in either direction. Mean square averages squared standardised changes. Slopes relate later ratings to earlier ratings from separate fits, with intervals from resampling tasks.}
\label{tab:across}
\centering\small
\begin{tabular}{lrrrrc}
\toprule
Tournaments & Entries & Pairs & Beyond & Mean square & Slope \\
\midrule
First, second & 10 & 45 & 0 & 0.67 & 1.09 (1.01 to 1.16) \\
Second, third & 7 & 21 & 2 & 1.82 & 0.89 (0.76 to 1.01) \\
First, third & 7 & 21 & 1 & 0.94 & 0.98 (0.89 to 1.06) \\
\midrule
All & & 87 & 3 & 1.01 & \\
 
\bottomrule
\end{tabular}
\end{table}

\FloatBarrier
\begin{figure}[!htbp]
\centering
\begin{minipage}{0.64\linewidth}
\begin{tikzpicture}
\begin{axis}[width=\linewidth, height=3.6cm, xlabel={Chance the earlier ratings give the favourite}, ylabel={Share of games it won}, xmin=0.47, xmax=1.01, ymin=0.40, ymax=1.01, xtick={0.5,0.6,0.7,0.8,0.9,1.0}, ytick={0.4,0.5,0.6,0.7,0.8,0.9,1.0}, tick label style={font=\scriptsize}, label style={font=\small}, legend style={font=\scriptsize, at={(0.03,0.97)}, anchor=north west, draw=none, fill=none}, legend cell align=left, grid=major, grid style={black!10}, error bars/y dir=both, error bars/y explicit, error bars/error bar style={line width=0.5pt}, error bars/error mark options={rotate=90, mark size=1.5pt, line width=0.5pt}]
\addplot[black!45, dashed, domain=0.47:1.01, samples=2, forget plot] {x};
\addplot[only marks, mark=*, mark size=1.8pt, serA] coordinates {(0.500,0.550) +- (0,0.055) -= (0,0.055) (0.585,0.563) +- (0,0.036) -= (0,0.036) (0.682,0.748) +- (0,0.050) -= (0,0.054) (0.737,0.779) +- (0,0.021) -= (0,0.023) (0.784,0.817) +- (0,0.017) -= (0,0.016) (0.842,0.881) +- (0,0.028) -= (0,0.030) (0.889,0.901) +- (0,0.016) -= (0,0.018) (0.928,0.940) +- (0,0.010) -= (0,0.010) (0.986,0.991) +- (0,0.002) -= (0,0.002)};
\addlegendentry{first $\rightarrow$ second}
\addplot[only marks, mark=triangle*, mark size=2.3pt, serB] coordinates {(0.508,0.447) +- (0,0.042) -= (0,0.041) (0.632,0.712) +- (0,0.042) -= (0,0.042) (0.677,0.694) +- (0,0.027) -= (0,0.028) (0.734,0.690) +- (0,0.026) -= (0,0.027) (0.766,0.718) +- (0,0.024) -= (0,0.025) (0.844,0.813) +- (0,0.014) -= (0,0.014) (0.878,0.896) +- (0,0.014) -= (0,0.014) (0.928,0.917) +- (0,0.009) -= (0,0.009) (0.981,0.973) +- (0,0.005) -= (0,0.005)};
\addlegendentry{first and second $\rightarrow$ third}
\end{axis}
\end{tikzpicture}
\end{minipage}
\caption{Among ten returning entries per tournament, observed win fractions versus earlier predictions for the favourite. Bars give 95\% intervals from resampling tasks. The diagonal marks perfect calibration.}
\label{fig:calibration}
\end{figure}
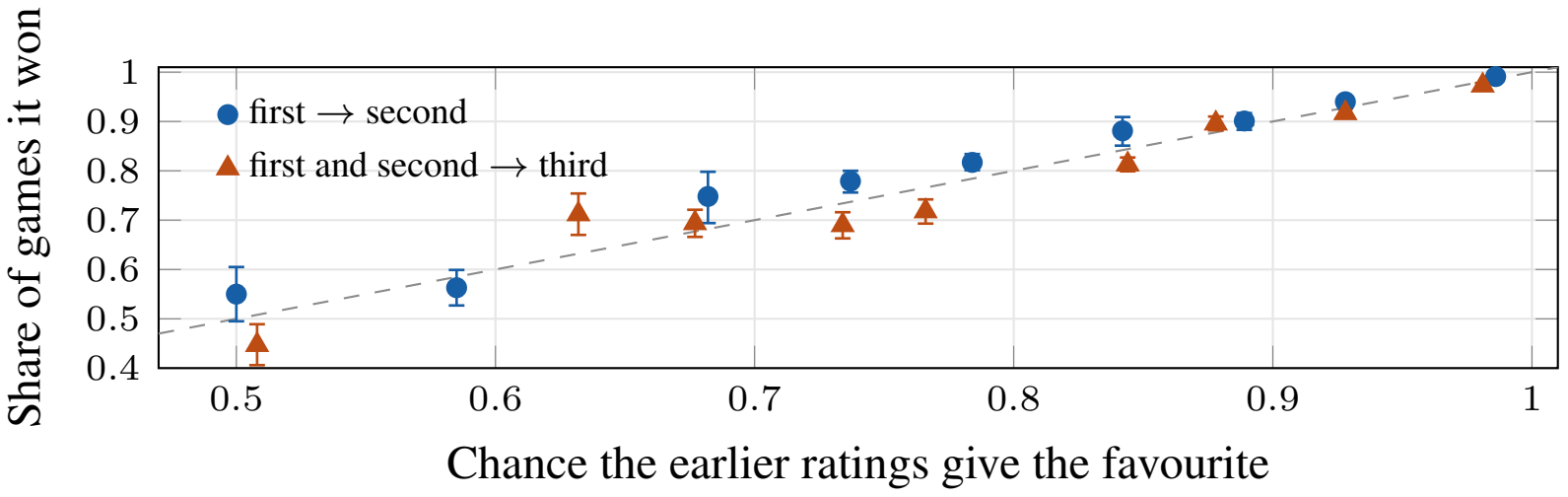

\paragraph{Calibration.}
Figure~\ref{fig:calibration} shows how well earlier ratings predict results for returning entries.$^\dagger$ We also tested each pair's fitted win probability on the games used to estimate it.$^\dagger$ At the 5\% level, the exact test rejected the fitted probability for \TOnePairMisfit\%, \TTwoPairMisfit\% and \TThreePairMisfit\% of pairs with at least 20 games.

\paragraph{Repeatability.}
We retested three entries at their original settings (Table~\ref{tab:second}). The leader failed too few tasks for reliable placement. For the other two entries, the intervals for placement changes included zero. The middle entry reproduced only \SecondMidSame\% of its original outcomes.

\begin{table}[!htbp]
\caption{Retests on 400 tasks. Solved gives retest and original successes on others' tasks. Gap is retest minus original placement (95\% task bootstrap interval). Same and Counts cover all tasks (both correct, retest only, original only, neither).}
\label{tab:second}
\centering\small
\begin{tabular}{lrcccc}
\toprule
Entry & Place & Solved & Gap & Same \% & Counts \\
\midrule
GPT-6 Astra high & 1 & 372 / 375 of 381 & -- & 97.8 & 388 / 3 / 6 / 3 \\
Qwen3.8-Flash-Next xhigh & 13 & 253 / 256 of 380 & $-$17 ($-$82 to $+$49) & 80.0 & 229 / 39 / 41 / 91 \\
Gemma 4 31B thinking & 22 & 103 / 109 of 390 & $-$14 ($-$65 to $+$37) & 87.2 & 86 / 22 / 29 / 263 \\
 
\bottomrule
\end{tabular}
\end{table}

\paragraph{Retesting Claude Fable 5.2.}
After the series we retested both effort settings on \RetestTasks{} tasks from tournament two. Before the retest we specified that agreement with tournament two would favour a change in tasks and agreement with tournament three a change in the served models. High led medium \RetestOriginals{} originally and \RetestCopies{} on retest. The change in log odds (\RetestChange{}, 95\% interval \RetestLow{} to \RetestHigh) was consistent with both zero and the shift across tournaments (\RetestSeriesChange{}). High and medium repeated \RetestHighSame\% and \RetestMediumSame\% of their original outcomes, respectively.

\FloatBarrier
\section{Admission, Allowance and Authors}
\label{app:policy}
Table~\ref{tab:policy} reports admission by attempt, output-limit failures and the relation between the score and the rating. We classified unsuccessful proposals from the referee's explanation. The distinction between a trivial task and an ill-posed task is approximate and the listed reasons do not exhaust all failures. Higher-rated entries more often succeeded on their first proposal. This can change the mix of authors even with equal slot allocations.

The tournament score and rating differ slightly because of missing grades and differences in opponent weighting. Restricting the fit to tasks graded for every entry, the rating and number solved still order two pairs differently in tournament one. They agree for every pair in tournaments two and three. The analysis excluding cut replies was planned. The other comparisons in Table~\ref{tab:policy} are exploratory.

\begin{table}[!htbp]
\caption{Admission and scoring by tournament. Failed-attempt percentages use all unsuccessful attempts. A cut reply exhausts the output allowance without a valid answer. The ladder without cut replies treats them as missing grades, and ``first entry'' names its highest-rated entry. With cut replies as failures the first entries are GPT-6 Astra high, GPT-6 Astra high and GPT-6.2 Astra high.}
\label{tab:policy}
\centering\small
\begin{tabular}{lccc}
\toprule
 & First & Second & Third \\
\midrule
Scored slots & 2{,}476 & 1{,}992 & 1{,}892 \\
\quad admitted at the first attempt (\%) & 54 & 67 & 74 \\
\quad admitted at a later attempt (\%) & 20 & 19 & 16 \\
\quad never admitted (\%) & 26 & 15 & 9 \\
Failed attempts & 2{,}631 & 1{,}360 & 923 \\
\quad too easy (\%) & 36 & 41 & 39 \\
\quad allowance spent without a task (\%) & 25 & 14 & 28 \\
\quad not well posed (\%) & 13 & 14 & 9 \\
\quad malformed (\%) & 12 & 9 & 8 \\
Rating against share admitted at first attempt ($\rho$) & 0.86 & 0.63 & 0.77 \\
\midrule
Solves cut at the allowance (\%) & 5.5 & 4.1 & 7.0 \\
Failures that are cut replies (\%) & 15 & 17 & 31 \\
Rating against median tokens per solve ($\rho$) & $-$0.70 & $-$0.68 & $-$0.77 \\
Ladder without cut replies: $\rho$ with the ladder & 0.996 & 0.989 & 0.995 \\
\quad largest move (points) & 80 & 90 & 133 \\
\quad first entry & GPT-6 Astra high & Gemini 4 Carbon high & Gemini 4 Neon high \\
\midrule
Score \eqref{eq:score} against rating ($\rho$) & 0.998 & 0.995 & 0.998 \\
\quad pairs of entries ordered differently & 2 of 300 & 3 of 190 & 1 of 171 \\
 
\bottomrule
\end{tabular}
\end{table}

\paragraph{Task difficulty in Figure~\ref{fig:level}.}
We fit the tournament's ladder on all its scored tasks and hold these ratings fixed. With $\sigma(x)=1/(1+10^{-x/400})$, the difficulty $d$ of a task solves
\[
  \sum_{e}\sigma(R_e-d) + \sigma(1500-d) = s + \tfrac{1}{2},
\]
where $e$ runs over the other entries with a counted attempt, $R_e$ is the rating of entry $e$ and $s$ is the number of these entries that solved the task. The author's own copy is left out. Another effort of the author's model counts like any other entry. The second term is the prior of the rating, half a virtual win and half a virtual loss against an entry at 1500. It keeps the difficulty finite when all or none of the others solve the task. An author's value is the median over its scored tasks, and every author had at least five. The horizontal coordinate is the author's rating in a fit without the tasks it wrote. We report the rank correlation across authors, with equal values sharing their mean rank, and a 95\% interval from 10,000 resamples of authors. In the supplement, \texttt{python3 analysis/ladder.py level -{}-tournament 1} prints the points, the correlation and the interval.\looseness=-1

\paragraph{Difficulty by author rank.}
In tournament one, peers solved \TOneLevelTop\%, \TOneLevelMid\% and \TOneLevelLow\% of tasks from the strongest, middle and weakest third of authors, respectively. In tournament three the corresponding rates were \TThreeLevelTop\%, \TThreeLevelMid\% and \TThreeLevelLow\%. We order authors by tournament rating and split them into thirds by count. For each author we average, over its tasks, the share of other entries that solve the task. We then average over the authors of a third.

\newpage
\paragraph{Home success and forecasts for peers.}
Counting warm-up tasks, only \TOneHomeOnTarget{}, \TTwoHomeOnTarget{} and \TThreeHomeOnTarget{} authors achieved a home success rate between 35\% and 65\% (rates on scored tasks in Section~\ref{sec:level}). Proposition~\ref{prop:midpoint} predicts an optimum above 50\% for an author stronger than every peer. All authors except the two lowest-rated in tournament one exceeded the target. Authors underestimated peer success by \TOneForecastBias{}, \TTwoForecastBias{} and \TThreeForecastBias{} percentage points on average. Their forecasts correlated with observed peer success at \TOneForecastRho{}, \TTwoForecastRho{} and \TThreeForecastRho{}.

\paragraph{Solver forecasts.}
After the series we asked \FcEntries{} entries from tournament one for success probabilities on placement tasks they had not written. We showed each original task and asked for a forecast without solving it. Six entries used their lowest effort because their registered effort exhausted the short forecast budget. We retained \FcForecasts{} forecasts from \FcReplies{} replies. The rest were cut before the forecast appeared (Table~\ref{tab:selfforecast}).

Each entry gave higher forecasts to tasks it solved more often than chance would predict. Areas under the receiver operating characteristic curve ranged from \FcAreaLow{} to \FcAreaHigh{} and correlated with rating at \FcAreaRho{} (95\% interval \FcAreaRhoLow{} to \FcAreaRhoHigh). All \FcEntries{} underestimated their success on average. Across \FcForecasts{} forecasts the mean prediction was \FcMean{} and the observed success rate was \FcSolved{}. Even tasks assigned less than 10\% probability were solved \FcLowBinSolved\% of the time. For forecasts of 90\% or more the observed rate was \FcHighBinSolved\%. Only \FcSkillAbove{} entries matched or improved on the Brier score \citep{brier} of a constant forecast at their observed success rate, neither clearly. These results concern one wording and a short budget. They do not establish why authors choose relatively easy tasks.

\citet{barkan2026} found the opposite pattern when models forecast their success on Python programming tasks. The studies differ in tasks, models and forecasting conditions.

\begin{table}[!htbp]
\caption{Solver forecasts. Area measures how often a solved task received a higher forecast than a failed one. Intervals resample tasks. An asterisk marks entries queried at their lowest effort.}
\label{tab:selfforecast}
\centering\small
\begin{tabular}{lrccc}
\toprule
Entry & Forecasts & Mean forecast & Solved & Area \\
\midrule
GPT-6 Astra high & 381 & 0.79 & 0.98 & 0.89 (0.78 to 0.98) \\
GPT-6.1 Sol high & 383 & 0.77 & 0.97 & 0.88 (0.76 to 0.96) \\
GPT-6 Astra medium & 382 & 0.77 & 0.94 & 0.80 (0.70 to 0.89) \\
GPT-6.1 Sol medium & 379 & 0.74 & 0.89 & 0.81 (0.75 to 0.87) \\
Claude Opus 5.5 high & 371 & 0.54 & 0.90 & 0.70 (0.62 to 0.79) \\
Claude Opus 5 high & 304 & 0.46 & 0.85 & 0.76 (0.68 to 0.83) \\
GPT-5.6 Sol high$^*$ & 374 & 0.75 & 0.85 & 0.82 (0.76 to 0.87) \\
Claude Opus 5.5 medium & 377 & 0.51 & 0.84 & 0.65 (0.58 to 0.72) \\
Claude Sonnet 5.5 high$^*$ & 368 & 0.39 & 0.81 & 0.66 (0.59 to 0.73) \\
Grok 4.6 high$^*$ & 382 & 0.26 & 0.72 & 0.70 (0.64 to 0.75) \\
Grok 4.7 high$^*$ & 311 & 0.29 & 0.67 & 0.69 (0.63 to 0.75) \\
Qwen3.8-Flash-Next xhigh$^*$ & 302 & 0.42 & 0.66 & 0.68 (0.62 to 0.75) \\
Claude Sonnet 5 high & 281 & 0.24 & 0.54 & 0.63 (0.57 to 0.69) \\
MiMo-V2.6-Flash thinking$^*$ & 382 & 0.51 & 0.53 & 0.70 (0.64 to 0.75) \\
GPT-6 Luna high & 291 & 0.35 & 0.47 & 0.82 (0.77 to 0.87) \\
 
\bottomrule
\end{tabular}
\end{table}

\FloatBarrier
\paragraph{Repetition.}
We measure similarity as one minus normalised compression distance \citep{ncd}. Two tasks by the same author within a family count as near copies if they exceed the 99th percentile of similarity between different authors in that family. The fractions of within-author pairs flagged are 7.4\%, 7.7\% and 7.9\%. In successive tournaments, 8 of 25, 7 of 20 and 7 of 19 authors exceed 10\%. Repetition correlates negatively with solver rating ($-0.89$, $-0.91$, $-0.77$).

Manual inspection of 60 flagged pairs found five copies with small edits, 25 repetitions of a construction and 30 similarities in form alone. This diagnostic can therefore flag shared formatting. It does not check all cross-tournament duplicates or detect prior exposure during training.

\clearpage
\section{Authored and Generated Tasks}
\label{app:generated}
\paragraph{Design.}
The panel comprises the five leading models in tournament one, one entry per model, and the entries at ranks 8, 11, 14, 17 and 20. We reuse their responses to the \GenAuthTasks{} scored tasks of that tournament. We fixed the generator design and primary comparisons after the series but before running the generated tasks.

Each family has a hand-built generator with difficulty tiers. The default arm (as shipped) draws two, three and three tasks at the three documented tiers. For tuning, three panel members first solve four tasks at each available tier in every family (\GenTuningTasks{} tasks and \GenTuningSolves{} attempts). We choose the tier with the most games among those three, breaking ties towards the harder tier, and draw eight fresh tasks from it. The chosen tier exceeds the default range in \GenTuningBeyond{} of \OpsFamilies{} families and is the highest in \GenTuningHardest{}.

\paragraph{Output length.$^\dagger$}
The five leaders used \GenAuthTokens{} output tokens per attempt on peer tasks, \GenShipTokens{} at default tiers and \GenTuneTokens{} after tuning. Longer responses alone cannot tell us whether the generated tasks required deeper reasoning or more computation.\looseness=-1

\begin{table}[!htbp]
\caption{First-tournament panel. Each generator arm uses eight tasks per family. Intervals resample the \OpsFamilies{} families with replacement. Likeness averages within-family medians of one minus normalised compression distance, using distinct authors for~peer~tasks.~$^\dagger$Exploratory.}
\label{tab:generated}
\centering\small
\begin{tabular}{lccc}
\toprule
 & Authored & As shipped & Tuned \\
\midrule
Tasks & 1{,}824 & 200 & 200 \\
Decisive results among the five leaders per task & 1.26 (0.95 to 1.60) & 1.63 (1.12 to 2.19) & 3.07 (2.47 to 3.67) \\
Tasks that separate two leaders (\%) & 28 & 36 & 64 \\
Tasks that all five leaders solve (\%) & 71 & 59 & 28 \\
Decisive results among all ten per task & 12.1 (10.4 to 13.9) & 13.2 (11.0 to 15.4) & 17.2 (14.9 to 19.4) \\
Tasks that all ten solve (\%) & 28 & 14 & 2 \\
\midrule
Cost at list prices (dollars) & 5{,}016 & 711 & 1{,}687 \\
Decisive results among the leaders per 100 dollars & 46 (36 to 58) & 46 (33 to 61) & 36 (28 to 48) \\
Decisive results among all ten per 100 dollars & 440 (367 to 538) & 372 (261 to 538) & 204 (152 to 273) \\
\midrule
Rank correlation of its ladder with the authored ladder & & 0.99 & 0.98 \\
\quad random authored sets of the same spend, median & & 0.99 & 0.99 \\
\midrule
Output tokens per solve of the leaders$^\dagger$ & 10{,}100 & 19{,}500 & 33{,}900 \\
Leaders' failures that are cut at the allowance (\%)$^\dagger$ & 13 & 29 & 23 \\
\midrule
Likeness of two tasks of a family (0 to 1) & 0.29 & 0.38 & 0.30 \\
Spread of the solve share within a family (s.d.)$^\dagger$ & 0.19 & 0.13 & 0.13 \\
Decisive results won by the lower-rated entry (\%)$^\dagger$ & 14.3 & 12.5 & 8.8 \\
 
\bottomrule
\end{tabular}
\end{table}

\paragraph{Cost per decisive comparison.}
The peer arm charges all author requests, including unsuccessful attempts and warm-up proposals, the home solver's warm-up attempts, and the panel's solves. The two generator arms charge the panel's solves and the tuned arm also charges the tuning round. These list-price comparisons omit human development costs. They describe the recorded panel costs. Operating a full tournament involves additional solves outside the panel. The default generator produces \GenShipDiff{} more games per task among the leaders than the peer arm (95\% interval \GenShipDiffLow{} to \GenShipDiffHigh). Tuned tasks produce more than twice as many. The \GenByLeadersTasks{} peer tasks written by the five leaders yield \GenByLeaders{} games per task among those leaders versus \GenByOthers{} for the \GenByOthersTasks{} tasks from other entries.$^\dagger$

\paragraph{Reusing a tuned tier.}$^\dagger$
The tuned arm spends \$\GenTuneCost{} on \GenTuneTasks{} test tasks including \$\GenTuningCost{} for tuning. Its implied marginal cost is $(1687-521)/200=\$5.83$ per task. If the panel and rates stayed fixed, a budget of \$\GenAuthCost{} would buy about 771 tasks after tuning. At \GenTuneLeaders{} games per task this would yield about 47 games per \$100. This extrapolation illustrates the dependence on volume. We did not run that arm at the higher budget or measure paired ranking uncertainty at equal cost.

\paragraph{Variety.}$^\dagger$
Within a family, tasks from the same author are more similar than tasks from different authors (\GenAlikeOwn{} versus \GenAlikeAuth{}). The nearest task is by the same author in \GenStyleSame\% of cases against \GenStyleChance\% under random matching. The default generator gives similarity \GenAlikeShip{} overall and \GenAlikeTier{} within a tier. The tuned generator gives \GenAlikeTune{}, close to the between-author value. Compression measures form as well as content.

Peer-written tasks have a wider spread of solve rates. They also produce more wins by lower-rated entries, although the rating itself uses peer tasks. In samples of 200 tasks, counting patterns on tasks graded for all ten entries, the numbers of distinct outcome patterns are similar (\GenAuthPatterns{}, \GenShipPatterns{}, \GenTunePatterns{}). The resulting orders agree closely (Table~\ref{tab:generated}). No single measure here establishes semantic diversity.

\paragraph{Exposure to examples.}
A follow-up fixed before its run showed four solvers three solved examples from the same family or from other families. Same-family examples helped more on default generator tasks than on peer tasks by 4.5 percentage points (95\% interval $-0.7$ to $+9.6$), largely because of one solver, so the difference is unresolved.

\FloatBarrier
\paragraph{Third-tournament leaders.}$^\dagger$
We repeated the comparison for entries ranked first and third through sixth in tournament three. The 1,714 peer tasks yield 0.64 games per task among these five (95\% family interval 0.48 to 0.81), rising to 0.90 (0.67 to 1.17) on the 491 they authored. Default tiers yield 0.69 (0.27 to 1.21) and tuned tiers 1.92 (1.33 to 2.55). Tuned attempts use 3.5 times as many tokens as peer attempts. The four yields per \$100 are 29, 28, 32 and 34. For the top five, with Gemini 4 Neon high in place of Claude Fable 5.2 high, the same peer tasks yield \TThreeHeadToHead{} games per task (Table~\ref{tab:marks}). Gemini 4 Neon high, ranked second, did not attempt the generated tasks, so this comparison is silent on the first two places.

\section{Choosing and Testing the Warm-Up}
\label{app:control}
\paragraph{Purpose and number.}
The author starts each family without feedback. We chose two unscored warm-up slots after a pilot before the first tournament. Three leading models each wrote eight tasks in a row in three families and learned after each task whether their own copy had solved it. Six other models attempted the 72 tasks. They solved 85\% of the first tasks, 76\% of the second and third, and 50\% to 65\% of the fourth to eighth. Tasks three to six, the four that follow two warm-up tasks, were solved 12 percentage points less often than tasks one to four (95\% interval 7 to 15, resampling the nine sequences). Tasks five to eight gained little more, 14 points (10 to 19). In this pilot, two warm-up tasks captured most of the observed gain.\looseness=-1

A second, smaller pilot used the tournament's wording, which tells authors that warm-up tasks are unscored. Seven authors wrote 28 scored tasks after two warm-up tasks in two families. These were not harder than the first two tasks of the same authors and families written without warm-up slots (peers solved 86\% against 81\%). The two pilots disagree, so we planned the control arm below before reading any tournament result.

\paragraph{Position in the tournaments.}
From the first to the fourth scored slot, the share of tasks solved by entries of other models falls by 5.1, 4.8 and 7.8 percentage points in the three tournaments, while the home solver's rate changes by less than five points. Authors also see results of scored tasks along the way, so this trend does not isolate the warm-up tasks.

\paragraph{Control arm.}
Eight authors from tournament one repeated ten family sequences each without warm-up slots. We fixed the author selection rule before inspecting tournament results. The control produced \CtlTasksWithout{} tasks compared with \CtlTasksWith{} from the corresponding 80 sequences with warm-up slots. All eight entries attempted the control tasks.

We compared peer accuracy within each matched sequence and resampled the 80 sequence pairs 10,000 times. With the warm-up, peers solved \CtlOthersWith\% of tasks, versus \CtlOthersWithout\% without them. The difference of \CtlDiff{} percentage points (95\% interval \CtlLow{} to \CtlHigh) falls short of the planned five-point reduction and includes zero. The control does not establish whether the warm-up made later tasks harder. Other comparisons, including admission and the home solver's success rate, were also inconclusive.\looseness=-1
\FloatBarrier
\section{Sensitivity Analyses and Reuse}
\label{app:sensitivity}
We added the following analyses after examining the series. They ask how much the conclusions depend on the way we measure difficulty, link entries, select authors and match external results. Run \texttt{python3 analysis/sensitivity.py} from the supplement root to reproduce them with the default grading policy. These checks use only the supplied tables and are separate from the targets in Appendix~\ref{app:marks}.

\paragraph{Measuring difficulty without rating tasks.}
For each task we compute the failure fraction among graded peers, excluding the author's model at all efforts. We subtract the tournament mean of this fraction for that family. For each author we average the residuals first within family and then equally across families in which it had an admitted scored task. Finally we refit the tournament rating without that entry's authored tasks. The correlations of these ratings with the adjusted failure fractions are 0.94, 0.97 and 0.93. This check limits the influence of which families admit more of an author's proposals. It still conditions on admission.

\paragraph{Two efforts of one model.}
Ten times a model entered a tournament at both high and medium effort. By the measure above, the high-effort entry wrote the harder tasks in all ten pairs. Peer failure was higher by 1.7 to 12.0 percentage points (mean 6.3), and a sign test across families is significant at the 0.05 level for five pairs. This holds the model and developer fixed.

\paragraph{Holding the solvers fixed.}
Claude Opus 5 high, GPT-6 Astra high and medium, and GPT-6.1 Sol high played in all three tournaments. We require grades from all four entries and exclude tasks by these three models at any effort, leaving 1,353, 1,216 and 1,331 tasks. For each task we record the fraction of entries that solved it and whether at least one succeeded and another failed. We average within families, then equally across the 25 families. Changes in authors, service behaviour and admitted tasks can all contribute.

\paragraph{Reversing roles.}
The tasks above came from 20, 15 and 15 authors, respectively. To measure how well these authors solve problems, we use a separate set of tasks written by the four panel members. We keep only tasks with a grade for every author, leaving 327, 338 and 335 tasks. Each author's solve rate thus refers to the same problems within a tournament.

To measure how hard the panel found an author's tasks, we subtract the panel's mean accuracy in each family from its accuracy on each task in that family. For each author we average the differences within each family, then equally across the families it contributed to. Lower values mean harder tasks. Section~\ref{sec:discussion} reports the rank correlation between the authors' solve rates and the negative of these averages.

\paragraph{Do newcomers write harder tasks?}
The panel solved a smaller share of newcomers' tasks than of returners' tasks in 21 of 25 families in tournament two and 20 in tournament three. Weighting families equally within each group gives 91.4\% on newcomers' tasks ($n=866$) versus 94.7\% on returners' tasks ($n=350$) in tournament two and 90.8\% ($n=806$) versus 93.5\% ($n=525$) in tournament three. Among the authors in this comparison, the highest-rated returner ranked ninth in tournament two and sixth in tournament three.

To check how much of the difference might reflect author strength, we fit two linear regressions per tournament. We use one observation per author. The first regression predicts the panel's mean accuracy difference defined above from an intercept and an indicator for an entry competing for the first time. Adding the author's rating in that tournament changes the newcomer coefficient from $-3.2$ to $+0.9$ percentage points in tournament two and from $-2.7$ to $-1.4$ in tournament three. With 15 authors per tournament and little overlap at the top, we cannot separate the effects of newcomer status and strength with confidence.

\paragraph{Reconstructing missing comparisons.}
For Table~\ref{tab:link} we keep all earlier games and omit the current tasks written by the held-out entry $i$. On the remaining current tasks we hide its answers and retain those of all other entries, including any other effort of the same model. We fit Bradley--Terry using only data through the current tournament. To assess each method we reveal $i$'s answers and count wins against each newcomer on the remaining tasks graded for both. No pair tied.

Let $p_j$ be entry $j$'s fraction correct over all its earlier graded attempts and $q_j$ its fraction correct on the retained current tasks for which it has a grade. Raw accuracy compares $p_i$ with the newcomer's $q_j$. For adjusted accuracy we use the nine other returning entries $R_i$ to estimate a common change in log odds. With $\ell(p)=\log(p/(1-p))$, we compare
\[
  \ell(p_i) + \frac{1}{9}\sum_{k\in R_i}\bigl[\ell(q_k)-\ell(p_k)\bigr]
  \quad\text{with}\quad \ell(q_j).
\]
All fractions used here lie strictly between zero and one. The adjustment gives each returning entry equal weight. It can reflect changes in the models as well as in the tasks.

On the 180 pairs where adjusted accuracy and Bradley--Terry agree, both are right 179 times. Each recovers five of the remaining ten majorities. All six errors of the pooled fit occur among the eleven pairs with absolute fitted gaps below 18 points. We chose this threshold after inspecting the errors. Comparisons share entries and tasks, and the roster favours high-ranked returners. This exercise reconstructs an observed ordering using other solvers' current results. The separate prediction of games between returning entries in Section~\ref{sec:placement} uses only earlier results.

\newpage
\paragraph{Linking under a larger shift.}
The three tournaments differ little in difficulty, so Table~\ref{tab:link} is a mild test of linking. For a harder one, we split each tournament's tasks by author. Tasks by the weaker half of authors stand for an earlier tournament and tasks by the stronger half for the current one (74\% against 59\% solved in tournament one). Over 50 random draws of ten returning entries, raw accuracy recovers 84\%, 77\% and 84\% of head-to-head majorities, adjusted accuracy 97\%, 95\% and 96\%, and Bradley--Terry 97\%, 96\% and 96\%.

\paragraph{Changing the author pool.}
We refit after removing all tasks supplied by each of the two largest author groups and by both together. All entries retain their attempts on the remaining tasks. We compare each fit with the full order, then inspect the gap between the two entries with the highest original ratings (Table~\ref{tab:author-sensitivity}). The ranges show how the gap varies when we additionally omit one family at a time. The analysis changes both the mix and number of tasks, so a change of sign cannot by itself diagnose developer bias.

\begin{table}[!htbp]
\caption{Refitting the pooled ladder after excluding task authors. A positive gap favours Gemini 4 Neon high over GPT-6.2 Astra high. The last column spans 25 fits that each omit a different family.}
\label{tab:author-sensitivity}
\centering\small
\begin{tabular}{lrrrr}
\toprule
Authors omitted & Tasks left & Rank correlation & Gap (points) & Range (points)\\
\midrule
None & \SerTasks & 1.000 & $-1.4$ & $-32.5$ to $+32.6$\\
OpenAI & 3,511 & 0.996 & $+106.4$ & $+46.7$ to $+166.3$\\
Anthropic & 3,922 & 0.999 & $+9.3$ & $-23.9$ to $+48.3$\\
Both & 2,198 & 0.995 & $+178.3$ & $+128.0$ to $+293.6$\\
\bottomrule
\end{tabular}
\end{table}

\paragraph{Differences between families.}
Table~\ref{tab:families} describes the \OpsFamilies{} ranked families{}. Here we count only entries based on a different model from the author as peers. Admission ranges from 29\% to 99\% of scored slots. In tournament three peers solve between 61\% and 89\% of a family's tasks, and replies cut at the output allowance make up 2\% to 40\% of a family's peer failures over the series. The six families with the most games among the five leading entries of tournament three supply \TThreeTopSixFamiliesShare\% of the 909.\looseness=-1

\begin{table}[!htbp]
\caption{The ranked families. Admitted is the share of scored slots with an admitted task and Cut the share of peer failures that reached the output allowance, both over the series. Solved is the share of graded peer attempts in each tournament, whose fields differ. Games counts decisive comparisons among the five leading entries of tournament three.}
\label{tab:families}
\centering\small
\begin{tabular}{rllrrrrrr}
\toprule
 & & & & \multicolumn{3}{c}{Solved (\%)} & & \\
\cmidrule(lr){5-7}
Family & Operation & Picture & Admitted (\%) & T1 & T2 & T3 & Cut (\%) & Games \\
\midrule
1 & Planning &  & 82 & 67 & 81 & 82 & 20 & 24 \\
2 & Planning & yes & 97 & 45 & 59 & 65 & 2 & 50 \\
3 & Deduction & yes & 94 & 73 & 78 & 79 & 5 & 34 \\
4 & Planning &  & 99 & 80 & 85 & 85 & 12 & 12 \\
5 & Construction &  & 99 & 60 & 71 & 71 & 39 & 73 \\
6 & Deduction &  & 98 & 76 & 87 & 83 & 4 & 12 \\
7 & Planning &  & 89 & 65 & 72 & 70 & 22 & 80 \\
8 & Abduction &  & 86 & 80 & 86 & 89 & 16 & 22 \\
9 & Induction &  & 84 & 70 & 83 & 79 & 12 & 24 \\
10 & Abduction &  & 68 & 65 & 80 & 82 & 21 & 12 \\
11 & Deduction &  & 91 & 72 & 82 & 81 & 21 & 42 \\
12 & Construction &  & 98 & 75 & 77 & 83 & 18 & 8 \\
13 & Planning &  & 91 & 57 & 69 & 74 & 12 & 20 \\
14 & Abduction &  & 87 & 79 & 88 & 83 & 20 & 40 \\
15 & Deduction &  & 75 & 48 & 68 & 64 & 23 & 62 \\
16 & Induction &  & 75 & 33 & 51 & 66 & 22 & 27 \\
17 & Construction &  & 58 & 71 & 88 & 89 & 25 & 4 \\
18 & Construction &  & 80 & 37 & 53 & 61 & 27 & 111 \\
19 & Construction &  & 80 & 63 & 73 & 75 & 28 & 12 \\
20 & Deduction &  & 29 & 38 & 68 & 68 & 18 & 28 \\
21 & Induction &  & 94 & 55 & 61 & 64 & 40 & 52 \\
22 & Abduction &  & 67 & 61 & 78 & 80 & 16 & 32 \\
23 & Construction &  & 89 & 40 & 60 & 64 & 15 & 100 \\
24 & Construction &  & 66 & 69 & 80 & 84 & 14 & 16 \\
25 & Induction &  & 82 & 77 & 87 & 87 & 5 & 12 \\
\bottomrule
\end{tabular}
\end{table}

\paragraph{Matching external results.}
We read all six measures on 15 December 2026. Artificial Analysis reports its Intelligence Index v5.0.2 \citep{aaindex}. The Epoch Capabilities Index \citep{epochhub} and FrontierMath Tier 4 v2 \citep{frontiermath} provide one value per model, using the best recorded score for FrontierMath. Arena \citep{chatbotarena} supplies style-controlled text preferences (22 November), agent scores (12 December) and web development scores (13 December). We use the higher effort of entries tested twice. An external row can represent a different or unspecified effort. Restricting to exact reported effort matches gives correlations of 0.94 for Artificial Analysis ($n=27$), 0.90 for chat ($n=11$), 0.77 for agents ($n=9$) and 0.83 for code ($n=10$). We use average ranks for tied values in these exploratory analyses. Each restriction changes which models enter the comparison.

\paragraph{Cost per attempt.$^\dagger$}
For each entry we take mean input and output tokens per attempt in its last tournament, including unsuccessful attempts. Sixteen entries played more than once. We use their changes in token use to put the means on the scale of tournament three. For entries last seen in tournament one we multiply input and output means by approximately 1.12 and 1.351, respectively. For tournament two the factors are 1.08 and 1.083. We use observed means for tournament three. This adjustment assumes the change in task mix affects absent entries in the same proportion as returning entries.

We exclude the cost of writing tasks and use prices recorded on 15 December 2026. We apply list prices to proprietary models. For open weights we take the lower quartile of host prices separately for input and output, excluding hosts known to use a different precision. Separate price quartiles for input and output may come from different hosts. Multiplying the adjusted means by the corresponding rates and adding gives the estimated cost of an attempt, whether or not it succeeds. In the supplement, \texttt{frontier.py} refits the ratings and uses the adjusted means and rates in \texttt{costs.csv} to reproduce Table~\ref{tab:cost-ladder} and Figure~\ref{fig:price}. It checks for dominance before rounding. An entry dominates another if it rates at least as high and costs at most as much, with at least one strict inequality.

\paragraph{Scope of reuse.}
\href{https://frontierladder.ai/data.html}{Frontier Ladder} publishes ratings, intervals and head-to-head results. Its \href{https://frontierladder.ai/}{interactive ladder} compares entries by operation.  The supplement supports refitting the rankings and regrading the five demonstration families. It excludes the ranked families, the full runner and replies from follow-up experiments. The published hashes can identify the original outputs if we release them later.

We release the outcome tables, aggregate rankings on Frontier Ladder{} and demonstration rules, tasks and replies under Creative Commons Attribution 4.0. The scripts and demonstration referees use the MIT licence. Third-party prices and external scores remain under their sources' terms. Neither licence extends to the ranked families.
\end{document}